\documentclass{article} 
\usepackage{iclr2027_conference,times}

\usepackage{amsmath,amsfonts,bm}

\def\eqref#1{equation~\ref{#1}}

\def\1{\bm{1}}

\DeclareMathAlphabet{\mathsfit}{\encodingdefault}{\sfdefault}{m}{sl}
\SetMathAlphabet{\mathsfit}{bold}{\encodingdefault}{\sfdefault}{bx}{n}

\usepackage{url}
\usepackage[utf8]{inputenc}     
\usepackage[T1]{fontenc}        
\usepackage{microtype}          
\usepackage{booktabs, multirow} 
\usepackage{graphicx}           
\usepackage{subcaption}         
\usepackage[inline]{enumitem}   
\usepackage{csquotes}           
\usepackage{amsmath}            
\usepackage{amsfonts}           
\usepackage{amssymb}            
\usepackage{amsthm}             
\usepackage{bm}                 
\usepackage{esint}              
\usepackage{nicefrac}           
\usepackage{siunitx}            
\usepackage[dvipsnames]{xcolor} 
\usepackage[colorlinks=true, allcolors=Blue]{hyperref} 
\usepackage{lipsum}             
\usepackage[ruled,vlined,noend]{algorithm2e}
\usepackage{csquotes}           
\usepackage{float}
\usepackage{placeins}
\usepackage[table]{xcolor}
\usepackage{tikz}
\usetikzlibrary{arrows.meta, patterns, decorations.pathreplacing}

\definecolor{fl1}{HTML}{9584FF}  
\definecolor{fl2}{HTML}{E466A1}  
\definecolor{fl3}{HTML}{FF914D}  
\definecolor{fl4}{HTML}{FFCE66}  
\definecolor{cBand}{HTML}{EFEFF3}   
\newcommand{\blk}[4]{\draw[win=#1] (#2,#4) rectangle ({#3+0.9},{#4+1});}
\newcommand{\cnd}[4]{%
  \fill[white] (#2,#4) rectangle ({#3+0.9},{#4+1});
  \fill[pattern=north east lines, pattern color=#1!55!black] (#2,#4) rectangle ({#3+0.9},{#4+1});
  \draw[#1!55!black, line width=0.35pt] (#2,#4) rectangle ({#3+0.9},{#4+1});}
\newcommand{\traj}[1]{%
  \foreach \c [count=\i from 0] in {#1} \draw[win=\c] (\i,1.5) rectangle ++(0.9,1);}
\newcommand{\badge}[2]{\node[badge] at (-1.9,{#1+0.5}) {#2};}
\newcommand{\ptitle}[2]{\node[anchor=west, inner sep=0pt] at (-2.6,16.6)
  {\textbf{(#1)}~#2};}
\DeclareMathOperator{\Uniform}{Uniform}
\newcommand*{\grad}[1]{\nabla_{\!{#1}}}

\title{Chromatic Gibbs Sampling for Long-Range Data Assimilation}

\author{Fanny Bodart\\
University of Liège\\
\texttt{fbodart@uliege.be} \\
\And
Gérôme Andry\\
University of Liège\\
\texttt{gandry@uliege.be} \\
\And
François Rozet \\
University of Liège\\
\texttt{francois.rozet@uliege.be}
\AND 
Gilles Louppe\\
University of Liège\\
\texttt{g.louppe@uliege.be}
}

\iclrfinalcopy 
\begin{document}

\maketitle

\begin{abstract}
Estimating the state of an evolving system from intermittent, noisy observations is a central scientific problem known as data assimilation (DA). For long-range DA, such as atmosphere or ocean state estimation, training generative models directly can be prohibitively expensive. The standard alternative is to compose models with short time horizons at inference. Existing composition methods, however, fail to sample from the target assimilation distribution, either due to approximations or intrinsic flaws. Drawing from the Gibbs sampling and graphical model literature, we introduce GiBBS, an iterative method for composing Markov-local generative models that provably converges to the target distribution under reasonable assumptions. We validate and ablate our method on the classical Ornstein-Uhlenbeck system, before scaling it to high-dimensional Kuramoto-Sivashinsky and turbulent Navier-Stokes systems. Across these experiments, GiBBS consistently and substantially improves upon its initial guess in few (1-16) cycles, highlighting its potential for operational assimilation.
\end{abstract}
\section{Introduction}

Reconstructing the state of a complex dynamical system from partial and noisy observations, a problem known as data assimilation \citep{lorenc_analysis_1986,dimet_variational_1986,carrassi_data_2018, rozet2023, huang_diffda_2024, savary2026}, is central to weather forecasting and reanalysis, ocean state estimation, epidemiology and many other scientific and engineering applications \citep{andry2025appa, DA_meteo, epidemiology, nadler_epidemiological_2020, DA_pandya}. 
Rolling out an emulator forward in time is sufficient for forecasting, but assimilation asks for more: observations are scattered along the whole trajectory, and every state must be consistent with those that come after it as much as with those that come before. The task is therefore to sample the joint posterior $p(x_{1:L} \mid y)$ over an entire trajectory $x_{1:L}$ of length $L$, where $y$ denotes partial and noisy observations of the trajectory. Training a generative model over such horizons is prohibitively expensive, so practitioners instead rely on models with short temporal receptive fields, emulating windows of length $W \ll L$, which are composed at inference to cover the longer horizon $L$. Composing such local models to sample from $p(x_{1:L} \mid y)$ is the central challenge we address.

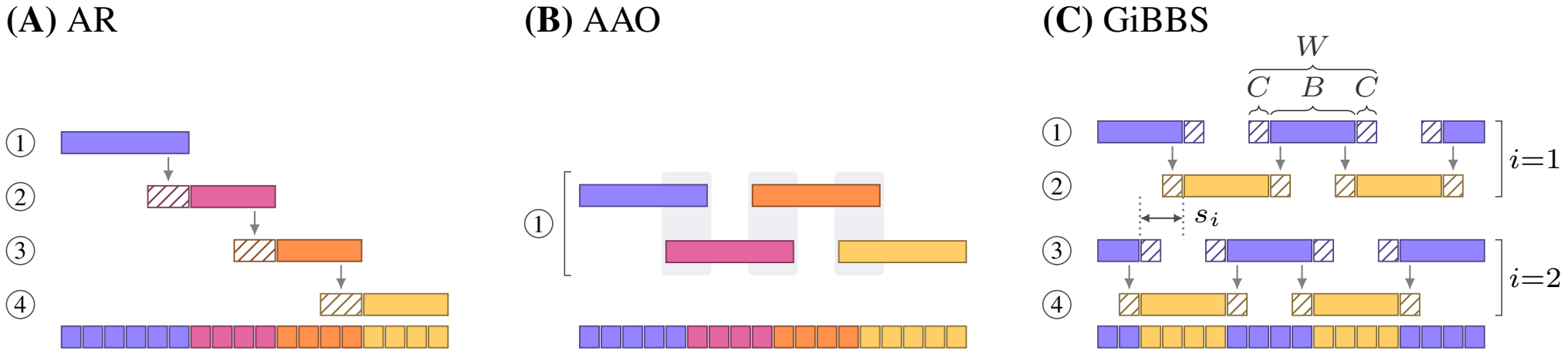
\begin{figure}[t]
\centering
\begin{tikzpicture}[x=1.85mm, y=1.85mm, font=\footnotesize,
  win/.style={draw=#1!55!black, fill=#1, line width=0.35pt},
  badge/.style={circle, draw=black!70, fill=white, line width=0.3pt, inner sep=0pt,
                minimum size=2.4mm, font=\tiny},
  arr/.style={-{Latex[length=1mm, width=0.9mm]}, black!50, line width=0.4pt,
             shorten <=0.9pt, shorten >=0.9pt},
  guide/.style={black!55, densely dotted, line width=0.5pt},
  brace/.style={decorate, decoration={brace, amplitude=2pt, raise=0.5pt},
                black!80, line width=0.3pt}]
 
\begin{scope}
  \ptitle{A}{AR}
  \blk{fl1}{0}{5}{10.5}                                \badge{10.5}{1}
  \cnd{fl2}{4}{5}{8}    \blk{fl2}{6}{9}{8}             \badge{8}{2}
  \cnd{fl3}{8}{9}{5.5}  \blk{fl3}{10}{13}{5.5}         \badge{5.5}{3}
  \cnd{fl4}{12}{13}{3}  \blk{fl4}{14}{17}{3}           \badge{3}{4}
  \foreach \a/\y in {4/8, 8/5.5, 12/3}
    \draw[arr] (\a+0.95,\y+2.5) -- (\a+0.95,\y+1);
  \traj{fl1,fl1,fl1,fl1,fl1,fl1,fl2,fl2,fl2,fl2,fl3,fl3,fl3,fl3,fl4,fl4,fl4,fl4}
\end{scope}
 
\begin{scope}[xshift=24*1.85mm]
  \ptitle{B}{AAO}
  \foreach \a in {4, 8, 12}
    \fill[cBand, rounded corners=0.4mm] (\a-0.2,4.85) rectangle (\a+2.1,9.65);
  \blk{fl1}{0}{5}{8.05}  \blk{fl3}{8}{13}{8.05}
  \blk{fl2}{4}{9}{5.45}  \blk{fl4}{12}{17}{5.45}
  \draw[black!70, line width=0.3pt] (-0.4,4.85) -- (-0.7,4.85) -- (-0.7,9.65) -- (-0.4,9.65);
  \badge{6.75}{1}
  \traj{fl1,fl1,fl1,fl1,fl1,fl2,fl2,fl2,fl2,fl3,fl3,fl3,fl3,fl4,fl4,fl4,fl4,fl4}
\end{scope}
 
\begin{scope}[xshift=48*1.85mm]
  \ptitle{C}{GiBBS}
 
  \blk{fl1}{0}{3}{11}     \cnd{fl1}{4}{4}{11}
  \cnd{fl1}{7}{7}{11}     \blk{fl1}{8}{11}{11}    \cnd{fl1}{12}{12}{11}
  \cnd{fl1}{15}{15}{11}   \blk{fl1}{16}{17}{11}
  \badge{11}{1}
  \draw[brace] (7,12.2) -- (7.9,12.2) node[midway, above=1.5pt, font=\scriptsize] {$C$};
  \draw[brace] (8,12.2) -- (11.9,12.2) node[midway, above=1.5pt, font=\scriptsize] {$B$};
  \draw[brace] (12,12.2) -- (12.9,12.2) node[midway, above=1.5pt, font=\scriptsize] {$C$};
  \draw[brace] (7,14.1) -- (12.9,14.1) node[midway, above=1.5pt, font=\scriptsize] {$W$};
  \cnd{fl4}{3}{3}{8.5}    \blk{fl4}{4}{7}{8.5}    \cnd{fl4}{8}{8}{8.5}
  \cnd{fl4}{11}{11}{8.5}  \blk{fl4}{12}{15}{8.5}  \cnd{fl4}{16}{16}{8.5}
  \badge{8.5}{2}
  \foreach \f in {3, 8, 11, 16}
    \draw[arr] (\f+0.45,11) -- (\f+0.45,9.5);
 
  \draw[guide] (3.95,8.5) -- (3.95,6.5);
  \draw[guide] (1.95,8.5) -- (1.95,6.5);
  \draw[{Latex[length=0.8mm, width=0.8mm]}-{Latex[length=0.8mm, width=0.8mm]},
        black!70, line width=0.4pt] (1.95,7.5) -- (3.95,7.5);
  \node[anchor=west, font=\scriptsize, inner sep=1pt] at (4.2,7.5) {$s_i$};
 
  \blk{fl1}{0}{1}{5.5}    \cnd{fl1}{2}{2}{5.5}
  \cnd{fl1}{5}{5}{5.5}    \blk{fl1}{6}{9}{5.5}    \cnd{fl1}{10}{10}{5.5}
  \cnd{fl1}{13}{13}{5.5}  \blk{fl1}{14}{17}{5.5}
  \badge{5.5}{3}
  \cnd{fl4}{1}{1}{3}      \blk{fl4}{2}{5}{3}      \cnd{fl4}{6}{6}{3}
  \cnd{fl4}{9}{9}{3}      \blk{fl4}{10}{13}{3}    \cnd{fl4}{14}{14}{3}
  \badge{3}{4}
  \foreach \f in {1, 6, 9, 14}
    \draw[arr] (\f+0.45,5.5) -- (\f+0.45,4);
 
  \foreach \ya/\yb/\lab in {8.5/12/1, 3/6.5/2} {
    \draw[black!70, line width=0.3pt] (18.4,\ya) -- (18.7,\ya) -- (18.7,\yb) -- (18.4,\yb);
    \node[anchor=west, font=\scriptsize, inner sep=1pt] at (18.8,{(\ya+\yb)/2}) {$i{=}\lab$};
  }
 
  \traj{fl1,fl1,fl4,fl4,fl4,fl4,fl1,fl1,fl1,fl1,fl4,fl4,fl4,fl4,fl1,fl1,fl1,fl1}
\end{scope}
 
\end{tikzpicture}
\caption{Composition strategies for local diffusion models. Colors indicate which window contributes to each portion of the long trajectory. Hatched segments highlight conditioning. \textbf{(A)} Autoregressive (AR) sequential rollout. \textbf{(B)} All-at-once (AAO): all windows are sampled in parallel. \textbf{(C)} Two cycles of Gibbs Block Blanket Sampling (GiBBS), highlighting the shift $s_i$.}
\label{composition_strategy}
\end{figure}

\paragraph{Autoregressive rollout (AR)} 
The first and most natural approach (Figure~\ref{composition_strategy}A), applicable to any conditional generative model, is to generate the trajectory one window at a time, in an autoregressive rollout. 
The posterior factorizes exactly as 
\begin{equation}
    p(x_{1:L} \mid y) = \prod_{t=1}^{L} p(x_t \mid x_{1:t-1}, y),
\end{equation} 
and a local model with receptive field $W$ approximates each factor by truncating the context to the $C$ previous states and the observations of the current window, $p(x_t \mid x_{1:t-1}, y) \approx p(x_t \mid x_{t-C:t-1}, y_t)$. \citet{shysheya2024} exploit this and roll out conditional diffusion processes, generating $W - C$ states per step conditioned on the $C$ previous ones. Each window is thus conditioned on an already-generated, self-consistent past, but the scheme is sequential in $L$ and every window is committed before the next is drawn, so errors accumulate along the rollout. Observations are incorporated at the level of each window, either through architectural conditioning or through zero-shot posterior sampling \citep{shysheya2024, chung2023diffusion, rozet2023, rozet2024learning, song_pseudoinverse-guided_2023}. This leaves the sampler blind to future observations by construction, since neither mechanism can constrain states that have not been drawn yet, and the resulting trajectories do not follow the correct posterior.

\paragraph{All-at-once sampling (AAO)} 
The second approach (Figure~\ref{composition_strategy}B), introduced by \citet{rozet2023}, removes this sequentiality by generating arbitrarily long trajectories in a single pass. Unlike AR, it is specific to score-based generative models, whose reverse diffusion is driven by the score of the noise-perturbed distribution at each noise level. Composing local models then amounts to assembling the score of the whole trajectory from scores of short windows which is made possible by the Markovian structure of dynamical systems. Writing $x_{-t}$ for all states except $x_t$, a \emph{Markov blanket} of $x_t$ is a subset $\mathcal{M}(x_t)$ such that
\begin{equation}
    p\big(x_t \mid x_{-t}\big) = p\big(x_t \mid \mathcal{M}(x_t)\big) \, . \label{markov_blanket}
\end{equation}
In other words, a variable is independent of all others given its Markov blanket. For a Markovian system of order $k$, the smallest blanket is the $k$ states on either side, $\mathcal{M}(x_t) = x_{t-k:t+k} \setminus \{x_t\}$. When the likelihood factorizes over frames, $p(y \mid x_{1:L}) = \prod_t p(y_t \mid x_t)$, the same locality holds for the posterior, $p(x_t \mid x_{-t}, y) = p(x_t \mid \mathcal{M}(x_t), y_t)$, where $y_t$ denotes the observations of $x_t$. The score of the trajectory then decomposes element-wise as $\grad{x_i} \log p(x_{1:L} \mid y) = \grad{x_t} \log p(x_t \mid \mathcal{M}(x_t), y_t)$, so that each element depends only on the local window $x_{t-k:t+k}$ and can be evaluated independently and \emph{in parallel}. This decomposition is exact for the clean trajectory and remains accurate at low diffusion noise levels \citep{rozet2023}, but becomes a rough approximation at high noise levels, requiring Langevin-based correction steps and limiting the speed at which information from the observations is propagated along the time axis. The method therefore struggles in forecasting or temporally-sparse observation settings \citep{shysheya2024, rozet2026generative}.

\section{Gibbs Block Blanket Sampling (GiBBS)} \label{sec:GiBBS}

Gibbs sampling \citep{geman_stochastic_1984, gelfand_sampling-based_1990} is a Markov chain Monte Carlo method for sampling from joint distributions that are intractable but whose conditionals are not. It redraws the variables in \emph{cycles} from their conditional given all the others, and after enough cycles, the chain is distributed according to the joint. For a dynamical system, Markov's properties make each of these updates local
\begin{equation}
    x_t\sim p(x_t \mid x_{-t}, y) = p(x_t \mid \mathcal{M}(x_t), y_t), \qquad t = 1, \ldots, L.
\end{equation}
We rely on this property to propose GiBBS (Algorithm~\ref{alg:gibbs}), a recomposition scheme that, unlike previous methods, samples from the target assimilation posterior $p(x_{1:L} \mid y)$, while remaining as parallelizable as all-at-once sampling.

\paragraph{Block \& Blanket} Proceeding one frame $x_t$ at a time converges to the posterior $p(x_{1:L} \mid y)$ \citep{geman_stochastic_1984}, but requires $L$ model evaluations per cycle and leaves most of the receptive field of the local model unused. Gibbs sampling, however, remains valid when several variables are redrawn jointly, and larger groups typically mix faster. We therefore work with blocks rather than single frames, splitting $x_{1:L}$ into $N$ disjoint blocks $b_{1:N}$ of size $B$, updated as
\begin{equation}
    b_n \sim p(b_n \mid \mathcal{M}(b_n), y_{b_n}), \qquad \mathcal{M}(b_n) = \{ b_{n-1}[-k:] \,;\, b_{n+1}[:k] \} \,  \qquad n = 1, \ldots, N,
\end{equation}
so that each block is conditioned only on the $k$ boundary states of its two neighbors and on the observations $y_{b_n}$ falling inside it. This is the minimal Markov blanket, but any wider strip of $C \geq k$ states on either side remains a valid blanket as well and leaves the conditional unchanged. Each block being drawn from its exact conditional, the blocked Gibbs sampler retains the convergence \citep{gelfand_sampling-based_1990, gonzalez_parallel_2011}. In practice, we choose $C \leq B$ such that a block and its blanket fill the receptive field of the local model, $B + 2C = W$ (Figure~\ref{composition_strategy}). Nothing beyond sampling a block conditioned on its blanket is required, so the scheme applies to any conditional generative model. In this work, we instantiate it with diffusion models, i.e. each block update is a full reverse diffusion from pure noise, with the blanket held fixed and observations enforced by architectural conditioning or zero-shot posterior sampling, as in AR and AAO.

\paragraph{Parallelism and cost} As we impose $B \geq C$, the conditioning strip of a block lies entirely within blocks of opposite parity. Same-parity blocks are therefore conditionally independent given their blankets and can all be updated at once. We call such a simultaneous update a \emph{half-cycle} and a \emph{cycle} the pair of half-cycles covering the whole trajectory. This is precisely the 2-colorable model of \citet{gonzalez_parallel_2011} which defines a \emph{$K$-coloring} of a Markov random field and sample all variables of the same color in parallel. Despite breaking the sequentiality of the classical Gibbs sampler, this Chromatic sampler remains ergodic and converges to the target distribution $p(x_{1:L} \mid y)$. GiBBS could use any number of colors, but our checkerboard layout admits a natural two-coloring, which is maximally parallel. Table~\ref{tab:complexity} compares its cost to that of AR and AAO, with $S$ diffusion steps and $I$ GiBBS cycles. In compute, AR and AAO evaluate each of the $N$ windows $S$ times for $NS$ denoiser evaluations, and GiBBS $I$ times as many. In time, AR remains sequential, whereas AAO batches all of its windows and GiBBS all the blocks of a same color. With $P$ processors, \citet{gonzalez_parallel_2011} show that a $K$-coloring yields a new joint sample in $O(N/P + K)$ time. Given enough parallel resources $P \in O(N)$, a GiBBS cycle thus reduces to two parallel passes, and the sampler takes $2IS$ sequential denoiser calls, independent of the trajectory length. This is fewer than the $NS$ calls of AR as soon as $N > 2I$. The number of cycles needed to converge however grows with the correlation length of the target posterior (Appendix~\ref{app:alpha_conv}).
\paragraph{Shift}
GiBBS further introduces a periodic \emph{shift} $s_i$ of the block layout (Algorithm~\ref{alg:gibbs}), which substantially improves mixing. With a fixed layout, the Markov blanket $\mathcal{M}(b_n)$ of a block always consists of the same states: they condition $b_n$ at every cycle, but are never redrawn together with it, so a state and its neighbours across a block boundary are never resampled jointly and the chain mixes slowly. We therefore shift the whole layout by $\lfloor B/2 \rfloor$ frames every other cycle, so that states separated by a boundary in one cycle fall inside the same block in the next. A similar shift of non-overlapping windows is used in image and cosmological field generation to avoid seams between windows \citep{frolov2024spotdiffusion, mishra_cosmo-fold_2026}, but between the denoising steps of a single reverse diffusion. Here, each half-cycle remains an exact block-Gibbs update, so the posterior is left invariant, and the shift costs nothing. Beyond mixing, it also shortens the burn-in of the chain, as shown in Section~\ref{sec:experiments}.
\begin{table}[h]
\centering
\caption{\textbf{Complexity of the samplers} for a trajectory of length $L$, with blocks of size $B$, $S$ diffusion steps, $I$ GiBBS cycles and $P$ parallel processes. $N = (L-2C)/B$ is the number of blocks. The number of corrections is a constant per diffusion step and is left out. The compute complexity (NFEs) of GiBBS is strictly worse, but its time complexity may be greatly reduced compared to AR given sufficient parallel resources $P \in O(N)$.}
\label{tab:complexity}
\footnotesize
\begin{tabular}{lccc}
\toprule
 & AR & AAO & \cellcolor{gray!15}GiBBS \\
\midrule
Compute complexity & $N S$ & $N S$ & \cellcolor{gray!15}$I N S$ \\
Time complexity & $N S$ & $\lceil N / P \rceil\, S$ & \cellcolor{gray!15}$I \lceil N / P \rceil\, S$ \\
\bottomrule
\end{tabular}
\end{table}

\begin{algorithm}
\SetAlgoLined
\DontPrintSemicolon
\SetKwFor{ForPar}{for}{do in parallel}{}
\caption{Gibbs Block Blanket Sampling (GiBBS)}
\KwIn{observations $y$, number of cycles $T$, block size $B$, Markov order $k$}
\KwOut{trajectory $x_{1:L} \sim p(x_{1:L} \mid y)$ (approximately)}
$x_{1:L} \leftarrow$ \texttt{init()} \tcp*{data sample, AR pass, or AAO sample}

\For{$i = 1$ \KwTo $I$}{
$s_i = \bigl((i-1) \bmod 2\bigr) \lfloor B/2 \rfloor$\;
Partition $x_{1:L}$ into $N = (L-2C)/B$ disjoint blocks, $b_n = x_{C+(n-1)B+1+s_i\,:\,C+nB+s_i}$\;  
  \ForPar{$n \in \{1, 3, 5, \dots\}$}{
    $b_n \sim p\bigl(b_n \mid \mathcal{M}(b_n),\, y_{b_n}\bigr)$ \tcp*{$\mathcal{M}(b_n) = \{b_{n-1}[-k:] \,;\, b_{n+1}[:k]\}$}
  }
  \ForPar{$n \in \{2, 4, 6, \dots\}$}{
    $b_n \sim p\bigl(b_n \mid \mathcal{M}(b_n),\, y_{b_n}\bigr)$\;
  }
}
\Return $x_{1:L}$\;
\label{alg:gibbs}
\end{algorithm}
\newpage
\section{Experiments} \label{sec:experiments}
\subsection{Ornstein-Uhlenbeck}
We discretize the Ornstein-Uhlenbeck (OU) \citep{ornstein_uhlenbeck} process as $x_{t+1} = \alpha x_t + \sqrt{1-\alpha^2}\,\varepsilon_i$, with $\alpha = 0.99$ and $\varepsilon_t \sim \mathcal{N}(0, 1)$. The process being Gaussian and stationary, the exact denoiser follows analytically from Gaussian identities \citep{sarkka2013}, so no network is trained in this section. Every posterior of interest is available in closed form as well: AR and GiBBS use an exact conditional denoiser, while AAO uses the prior denoiser its own recomposition scheme requires. All analytical denoisers are defined on windows of size $W = 16$, matching the short receptive fields assumed throughout.

For GiBBS, blocks are conditioned on a single neighboring frame on each side ($k = 1$), which suffices since OU processes are first-order Markov processes. The chain is initialized without any knowledge of the observations, from a random trajectory drawn from the dataset, and run for $T=64$ cycles to ensure convergence.

\subsubsection{Interpolation task}
The first and main task we consider is interpolation, which allows us to measure how information propagates, both qualitatively and quantitatively. The first and last windows of size $W = 16$ of a trajectory of length $L = 100$ are observed, leaving a gap of $L-2W = 68$ unobserved frames in between. For AR and GiBBS, the observed frames are simply held fixed and enter the exact conditional denoiser. For AAO, they are imposed via zero-shot posterior sampling through MMPS \citep{rozet2024learning} with a small observation covariance $\sigma_y^2 = 10^{-5}$, chosen for numerical stability. Since the prior is Gaussian and the observation operator linear, the resulting guidance is exact for that observation model. The composition strategy therefore remains the only source of error.

\begin{figure}
    \centering
     \includegraphics[width=\linewidth]{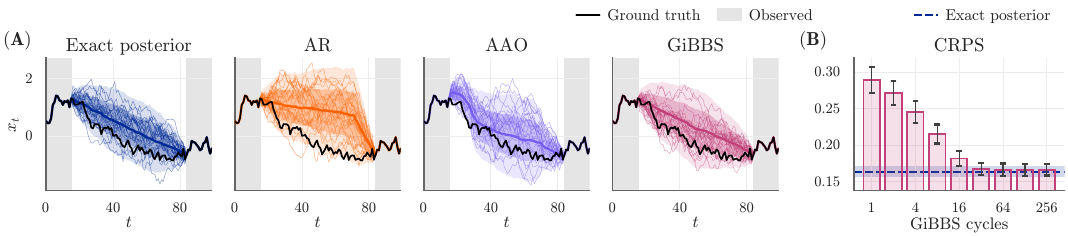}
    \caption{\textbf{(A)} Posterior samples for the Ornstein-Uhlenbeck interpolation task, 24 per method with their mean and quantile envelope. AR fails to anticipate the final observation window and reaches it through a visible discontinuity. \textbf{(B)} CRPS ($\downarrow$) against the number of cycles. GiBBS converges to the exact posterior given enough cycles, even from an initialization blind to the observations.}
    \label{OU}
\end{figure}

\paragraph{Results} 
Metrics are computed over $64$ held-out trajectories, with $128$ posterior samples each. AR visibly fails to anticipate future observations (Figure~\ref{OU}A): its trajectories drift back towards the prior across the unobserved gap, then are pulled abruptly onto the final constrained window, producing a discontinuity at the junction. The shape of the samples yielded by AAO does not follow the exact posterior envelope. GiBBS shows no such artifact and meets the constraints at both ends smoothly. The CRPS of the GiBBS chain decreases monotonically with the number of cycles and settles at the exact posterior level (Figure~\ref{OU}B), confirming convergence despite an initialization blind to the observations.

Table~\ref{tab:ou} confirms this quantitatively. GiBBS is well calibrated, attains the lowest skill and CRPS, and reaches the lowest $W_1$ to exact posterior samples of the three schemes, all while converging quickly to the posterior, forgetting its observation-blind start within twenty cycles.

\newpage
\paragraph{Effect of initialization and shift}
On this same setup, we study how the initialization of the chain and the layout shift $s_i$ affect the burn-in and mixing of GiBBS.

\begin{figure}[H]
    \centering
    \includegraphics[width=\linewidth]{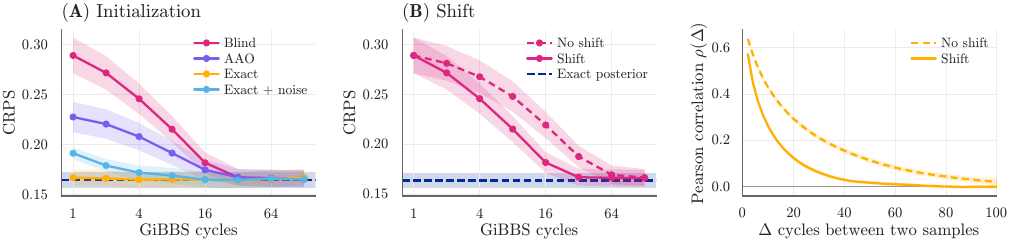}
    \caption{\textbf{Effect of initialization and shift on the burn-in and mixing.} \textbf{(A)} Influence of the initialization on the burn-in. \textbf{(B)} Influence of the shift on both the burn-in (left) and the mixing (right) of the chain.}
    \label{fig:convergence_ou}
\end{figure}

The initialization of the chain affects the quality of its early samples. As shown in Figure~\ref{fig:convergence_ou}A, an AAO start yields better samples than a blind start in the early cycles but shortens the burn-in only marginally. Indeed, AAO gets local portions of the trajectory right and its remaining error lies in the same slow, global mode as that of a blind start, which takes nearly as many cycles to correct. Conversely, starting from the exact posterior (available in closed form for OU) leaves the chain at the target, confirming that $p(x_{1:L} \mid y)$ is invariant under GiBBS. Adding independent white noise to each frame of that exact start shortens the burn-in. Frame-wise noise is mostly a fast and local error that a few cycles suffice to remove.

The shift acts on the performance of GiBBS at two levels. First, as shown in Figure~\ref{fig:convergence_ou}B (left), shifting every block $b_n$ by $\lfloor B/2 \rfloor$ frames every other cycle shortens the burn-in, halving the number of cycles required to reach the target posterior. 

Second, it accelerates mixing. To decouple this effect from the burn-in, the $128$ chains are initialized from the target posterior. Mixing is then measured through the autocorrelation of the chain: for a frame $i$, the Pearson correlation between two samples separated by $\Delta$ cycles is $\rho_i(\Delta) = \operatorname{Cov}(x^{(n)}_i, x^{(n+\Delta)}_i) / \sigma^2_i$, estimated over the chains and all cycles $n$, which we average over the $l$ frames of the interpolation gap, $\rho(\Delta) = \frac{1}{l}\sum_{t=1}^{l}\rho_t(\Delta)$. Shifting the block layout by $\lfloor B/2 \rfloor$ frames every other cycle decorrelates successive samples faster (Figure~\ref{fig:convergence_ou}B, right), a sign of accelerated mixing.

\begin{table}
\centering
\caption{\textbf{Ornstein-Uhlenbeck} (mean $\pm$ std over 64 ground truths). Interpolation observes the first and last 16 frames of $L = 100$, data assimilation observes one frame in 15 of $L = 226$ with noise variance $0.5$. $W_1$ is measured against the exact posterior on the unobserved frames. Every method conditions each of its windows on its inner observations in closed form, without guidance. AR and GiBBS also uses closed form for neighboring frames conditioning whereas AAO only locally condition on observations. NFEs are the number of denoiser evaluations per member, one window at one diffusion step. Time is the wall clock of one ensemble of 128 members on one NVIDIA RTX A5000.}
\label{tab:ou}
\footnotesize
\begin{tabular}{clcccccc}
\toprule
\textsc{Setup} & \textsc{Method} & Skill ($\downarrow$) & SSR ($\rightarrow1$) & CRPS ($\downarrow$) & $W_1$ ($\downarrow$) & NFEs & Time \\
\midrule
 & AR & $0.32${\scriptsize\,\color{black!65}$\pm$0.17} & $\mathbf{0.98}${\scriptsize\,\color{black!65}$\pm$0.68} & $0.22${\scriptsize\,\color{black!65}$\pm$0.12} & $4.01${\scriptsize\,\color{black!65}$\pm$1.41} & $1\,920$ & $0.8$\,s \\
 & AAO & $0.34${\scriptsize\,\color{black!65}$\pm$0.18} & $0.90${\scriptsize\,\color{black!65}$\pm$0.66} & $0.24${\scriptsize\,\color{black!65}$\pm$0.13} & $4.35${\scriptsize\,\color{black!65}$\pm$1.60} & $1\,920$ & $0.8$\,s \\
\multirow{-3}{*}{Interpolation} & \cellcolor{gray!15}GiBBS & \cellcolor{gray!15}$\mathbf{0.23}${\scriptsize\,\color{black!65}$\pm$0.10} & \cellcolor{gray!15}$1.05${\scriptsize\,\color{black!65}$\pm$0.50} & \cellcolor{gray!15}$\mathbf{0.17}${\scriptsize\,\color{black!65}$\pm$0.06} & \cellcolor{gray!15}$\mathbf{2.39}${\scriptsize\,\color{black!65}$\pm$0.06} & \cellcolor{gray!15}$184\,320$ & \cellcolor{gray!15}$21$\,s \\
\midrule
 & AR & $0.51${\scriptsize\,\color{black!65}$\pm$0.14} & $0.98${\scriptsize\,\color{black!65}$\pm$0.30} & $0.36${\scriptsize\,\color{black!65}$\pm$0.10} & $9.62${\scriptsize\,\color{black!65}$\pm$1.98} & $6\,144$ & $2.6$\,s \\
 & AAO & $0.41${\scriptsize\,\color{black!65}$\pm$0.10} & $0.96${\scriptsize\,\color{black!65}$\pm$0.25} & $0.29${\scriptsize\,\color{black!65}$\pm$0.07} & $7.61${\scriptsize\,\color{black!65}$\pm$0.84} & $6\,144$ & $2.3$\,s \\
\multirow{-3}{*}{Data assimilation} & \cellcolor{gray!15}GiBBS & \cellcolor{gray!15}$\mathbf{0.35}${\scriptsize\,\color{black!65}$\pm$0.07} & \cellcolor{gray!15}$\mathbf{1.00}${\scriptsize\,\color{black!65}$\pm$0.20} & \cellcolor{gray!15}$\mathbf{0.25}${\scriptsize\,\color{black!65}$\pm$0.05} & \cellcolor{gray!15}$\mathbf{5.97}${\scriptsize\,\color{black!65}$\pm$0.06} & \cellcolor{gray!15}$405\,504$ & \cellcolor{gray!15}$22$\,s \\
\bottomrule
\end{tabular}
\end{table}
\newpage
\subsubsection{Data Assimilation}
\begin{figure}[H]
    \centering
    \includegraphics[width=\linewidth]{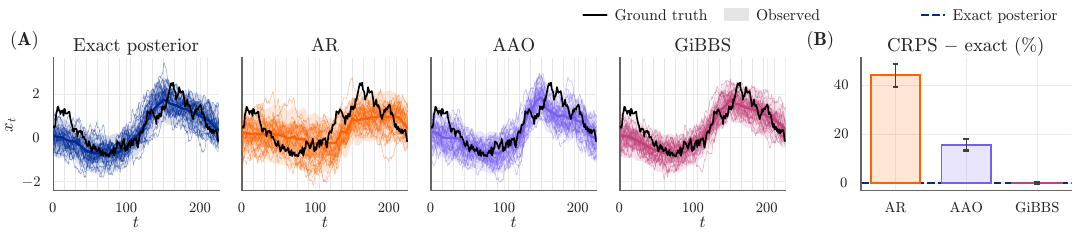}
    \caption{\textbf{(A)} Posterior samples for the Ornstein-Uhlenbeck Data Assimilation task, 24 per method with their mean and quantile envelope.  One frame in 15 is observed with noise variance $\sigma_y^2 = 0.5$, a spacing much shorter than the correlation time of the process ($\approx 100$ frames). \textbf{(B)} CRPS excess ($\downarrow$) over the exact posterior for all methods. While GiBBS converges given enough cycles, other methods remain substantially distant from the true target distribution.}
    \label{fig:periodicOU}
\end{figure}

The second task is a classical data assimilation setup: noisy observations are placed periodically along the trajectory, every $15$ frames of $L = 226$, while the autocorrelation length of the system is $-1/\ln \alpha \approx 100$ frames. Despite substantial observation noise ($\sigma_y^2 = 0.5$), the strong correlation of the system carries their influence far enough. Figure~\ref{fig:periodicOU} shows GiBBS converging to the exact posterior in this setup, while AR accumulates errors along its rollout despite the correlated observations.

\subsection{Kuramoto-Sivashinsky \& Kolmogorov}
\subsubsection{Experimental setup}\label{section:experimental_setup}
\paragraph{Systems}
All systems in this section are chaotic, with increasing dimensionality. Kuramoto-Sivashinsky (KS) \citep{kuramoto1978,sivashinsky1977} is a fourth-order nonlinear 1D PDE describing flame fronts, where the flame displacement $u$ evolves as $\partial_\tau u + u\partial_x u + \partial_x^2 u + \nu\partial_x^4 u = 0$ with $\nu = 1$, solved by an exponential time-differencing scheme on a periodic domain of length $64$ discretized over $64$ points, at $\Delta\tau = 0.8$. Kolmogorov flow \citep{kolmogorov} is a 2D incompressible Navier-Stokes flow at Reynolds number $Re = 1000$, whose velocity field $\bm{u}$ obeys $\dot{\bm{u}} = -(\bm{u}\cdot\nabla)\bm{u} + \tfrac{1}{Re}\nabla^2\bm{u} - \nabla p + \bm{f}$, with $\nabla\cdot\bm{u} = 0$. It is integrated in vorticity form at $256^2$ and stored coarsened to $64^2$, at $\Delta\tau = 0.2$. Despite their deterministic equations, the two systems are made stochastic (see Appendix~\ref{app:setup}).

\paragraph{Architectural conditioning}
We train a single local score network per dataset, shared across all methods, using a \emph{masked denoiser} as in MCVD \citep{voleti2022mcvd}: a binary mask $b \in \{0,1\}^{n+1}$ concatenated to the input marks which frames of the window $z^{i:i+n}$ are known and passed to the denoiser without noise. During training, the mask is drawn from four modes with equal probability: (1) \emph{unconditional}, $b = \mathbf{0}$, used by AAO; (2) \emph{forward}, $b = \mathbf{1}_{[0,\,C)}$ with $C \sim \Uniform(\{0,\dots,2k\})$, used by AR; (3) \emph{backward}, $b = \mathbf{1}_{[n+1-C,\,n+1)}$, its time-reversed counterpart; and (4) \emph{two-sided}, $b = \mathbf{1}_{[0,\,C)\,\cup\,[n+1-C,\,n+1)}$ with $C \sim \Uniform(\{0,\dots,k\})$, required by GiBBS. Denoisers see windows of $W = 9$ frames for KS, and $W = 5$ for Kolmogorov.

Each block $b_n$ is conditioned on a strip of $C$ states on either side. This strip coincides with the Markov blanket as soon as $C \geq k$, where $k$ is the Markov order of the system. Below this threshold, the conditional is no longer exact. KS is first-order Markovian, so $C = 1$ already suffices. For Kolmogorov, the shorter windows ($W = 5$) leave $C = 1$ as the only admissible choice, so GiBBS targets the posterior under the first-order Markov approximation of the coarse dynamics. Appendix \ref{app:kolmo} shows that using a bigger context size $C=2$ on a larger window does not improve the results. AR runs on the same grid: each step generates $B = W - 2C$ frames from the $2C$ previous ones, so both methods condition on the same number of frames, one-sided for AR and split across both sides for GiBBS. Further details are given in Appendix~\ref{app:setup}.
\paragraph{Observation setup}
Observations are generated as $y = \mathcal{A}(x) + \epsilon$. The observation operator $\mathcal{A}$ determines which part of the state is seen: it can select a subset of frames, retain only some components, or coarsen the field spatially, and combinations thereof. 
\subsubsection{Kuramoto-Sivashinsky}
The main observation setup for KS ($L = 254$) is one frame observed in $16$ at full spatial resolution, with noise $\sigma_y = 0.01$, leaving sparsity confined to the time axis. We tried three different chain initialization being either an AR pass, an AAO sample or a blind initialization based on a random trajectory from the dataset. As seen on OU, the chain converges to the exact posterior from any initialization given enough cycles, but an informed start yields better samples in the early cycles (Figure~\ref{fig:convergence_ou}A).

Table~\ref{tab:ks_cost} reports ensemble metrics for the three schemes on the data assimilation setup described above, over $48$ held-out trajectories with $16$ posterior samples each. After $16$ cycles, GiBBS obtains the best skill and CRPS of the three methods, regardless of the initialization of the chain. The AR initialization gives the best results at this budget, but a less informed start can be compensated with more cycles. As shown in Figure~\ref{fig:ks_cycles} (Appendix~\ref{App:KS}), a blindly initialized chain matches AR after only $8$ cycles, for fewer sequential calls than AR since $2I < N = 36$, and catches up with the AR-initialized chain after $64$ cycles. Despite its lower time complexity, GiBBS is slower than AR even when initialized blindly due to the sequential calls made by MMPS. Appendix \ref{app:mmps} lists the runtimes without posterior sampling. 

\begin{table}[h]
\centering
\caption{Kuramoto-Sivashinsky (mean $\pm$ std over 48 ground truths). One frame in 16 of $L = 254$ is observed, with noise $\sigma_y = 0.01$. GiBBS runs 16 cycles initialized from the AR pass, from the AAO draw, or blindly from training trajectories that ignore the observations. NFEs are the number of network evaluations per member, one window through the denoiser at one diffusion step, the initialization included. Time is the wall clock of one ensemble of 16 members on one NVIDIA RTX A5000.}
\label{tab:ks_cost}
\small
\begin{tabular}{lccccc}
\toprule
\textsc{Method} & Skill ($\downarrow$) & SSR ($\to 1$) & CRPS ($\downarrow$) & NFEs & Time \\
\midrule
AR & $0.27${\scriptsize\,\color{black!65}$\pm$0.02} & $1.15${\scriptsize\,\color{black!65}$\pm$0.09} & $0.11${\scriptsize\,\color{black!65}$\pm$0.01} & $13\,824$ & $11$\,min \\
AAO & $0.43${\scriptsize\,\color{black!65}$\pm$0.02} & $1.26${\scriptsize\,\color{black!65}$\pm$0.05} & $0.16${\scriptsize\,\color{black!65}$\pm$0.01} & $13\,824$ & $37$\,s \\
\cellcolor{gray!15}GiBBS (AR init.) & \cellcolor{gray!15}$\mathbf{0.12}${\scriptsize\,\color{black!65}$\pm$0.01} & \cellcolor{gray!15}$\mathbf{1.09}${\scriptsize\,\color{black!65}$\pm$0.11} & \cellcolor{gray!15}$\mathbf{0.05}${\scriptsize\,\color{black!65}$\pm$0.002} & \cellcolor{gray!15}$238\,080$ & \cellcolor{gray!15}$31$\,min \\
\cellcolor{gray!15}GiBBS (AAO init.) & \cellcolor{gray!15}$0.21${\scriptsize\,\color{black!65}$\pm$0.02} & \cellcolor{gray!15}$1.65${\scriptsize\,\color{black!65}$\pm$0.09} & \cellcolor{gray!15}$0.07${\scriptsize\,\color{black!65}$\pm$0.01} & \cellcolor{gray!15}$238\,080$ & \cellcolor{gray!15}$20$\,min \\
\cellcolor{gray!15}GiBBS (blind init.) & \cellcolor{gray!15}$0.26${\scriptsize\,\color{black!65}$\pm$0.02} & \cellcolor{gray!15}$1.66${\scriptsize\,\color{black!65}$\pm$0.07} & \cellcolor{gray!15}$0.08${\scriptsize\,\color{black!65}$\pm$0.01} & \cellcolor{gray!15}$224\,256$ & \cellcolor{gray!15}$20$\,min \\
\bottomrule
\end{tabular}
\end{table}

\begin{figure}[h]
    \centering
    \includegraphics[width=\linewidth]{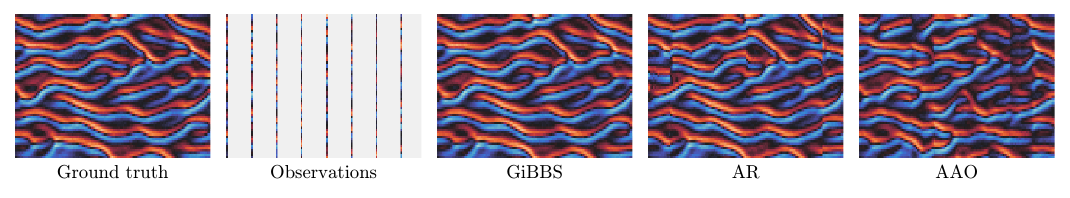}
    \caption{\textbf{Segment of a KS trajectory sampled from $1$ out of $16$ frames observed at full spatial resolution, for all methods.} AR diverges between observation sites and is pulled back at each one, leaving visible discontinuities. AAO also displays discontinuities, but at the window level as well: given the small overlap between windows, little information is exchanged between them, which causes inconsistencies in the trajectory. GiBBS, initialized from an AR pass, resolves the rollout artifacts and stays closest to the truth.}
    \label{fig:KS_qualitative}
\end{figure}

\begin{figure}
    \centering
    \includegraphics[width=\linewidth]{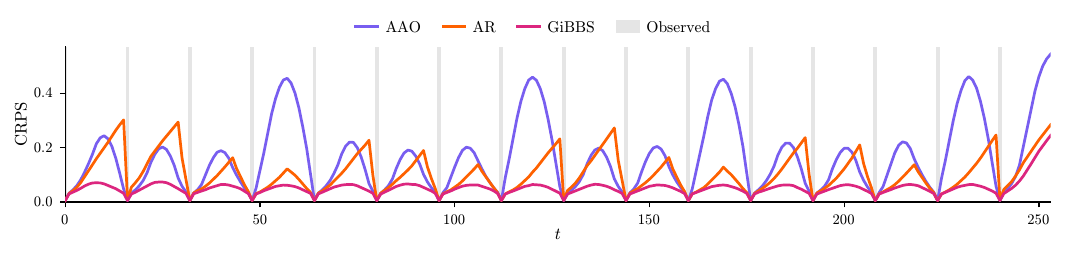}
    \caption{\textbf{CRPS over the trajectory for the three methods on Kuramoto-Sivashinsky}, averaged over $48$ ground truths. AAO fails to propagate information away from the observation sites, while AR stays consistent longer but eventually drifts and is abruptly stitched back onto the observations. GiBBS propagates information correctly, reaching a markedly lower CRPS than the other methods, and does so without inheriting the divergence of the AR pass it is initialized from.}
    \label{fig:CRPS_KS}
\end{figure}

Qualitative results illustrate how the composition strategies differ. On KS (Figure~\ref{fig:KS_qualitative}), the autoregressive rollout visibly diverges between observation sites before snapping back onto the next one, whereas AAO produces globally smoother trajectories that track the ground truth less closely. Figure~\ref{fig:CRPS_KS} resolves the CRPS frame by frame to show where these errors arise. As expected, AAO fails to propagate information away from the observation sites, while AR stays consistent longer but drifts as it advances without observations, blind to the future, and is abruptly pulled back once it reaches the next one. GiBBS, although initialized from an AR pass, inherits neither its drift nor its discontinuities, and propagates information correctly, with a much lower CRPS than both baselines.

\begin{figure}[H]
    \centering
    \includegraphics[width=\linewidth]{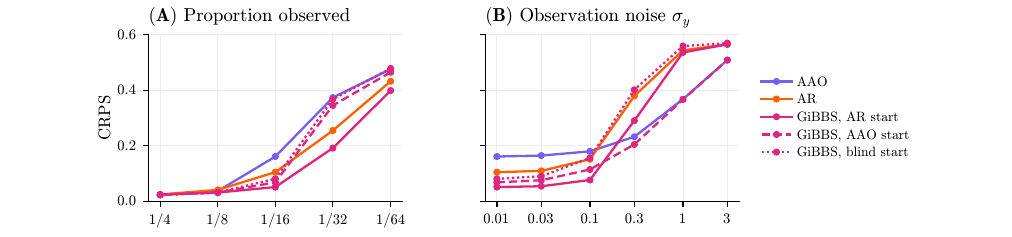}
    \caption{\textbf{Kuramoto-Sivashinsky: CRPS ($\downarrow$) for (A) varying sparsity (fixed $\sigma_y = 0.01$) and (B) varying observation noise (1 frame in 16).} \textbf{(A)} When observations are dense, the three methods perform alike, as the states between observations are tightly constrained. As they become sparser, observations have to be carried further along the horizon, and GiBBS consistently improves on its initialization in only $16$ cycles. \textbf{(B)} The same holds for observation noise up to a reasonable level. Once the noise is so large that observations are no longer informative, cycling stops improving the initialization, either because the trajectories are simply close to the prior, or because the learned models and zero-shot posterior sampling degrade out of distribution.}
    \label{fig:KS_sweeps}
\end{figure}

To assess the methods over a broader range of conditions, we run two ablations on KS, varying the proportion of observed frames and the observation noise (Figure~\ref{fig:KS_sweeps}). When observations are dense, they constrain every method strongly and all perform alike; as they become sparser, GiBBS significantly improves the propagation of information over its initialization. The same holds for observation noise, as long as observations remain informative.

\subsubsection{Kolmogorov}
For Kolmogorov ($L = 32$), we observe with $\sigma_y = 0.1$ one frame in $4$, spatially coarsened by an $8\times$ block mean. This assimilation setup is particularly hard because of the sparsity in both time and spatial axis. It can be seen in Figure~\ref{fig:kolmo_qualitative} that AR accumulates errors steadily along its rollout (further details in Appendix \ref{app:kolmo}) and no longer necessarily reconnects with the observations. AAO already performs well in this setting adapted from the experiments of \citet{rozet2023} (see quantitatively in Table \ref{tab:kolmogorov_cost}) but running GiBBS on top of it resolves the fine structure of the vortices. Appendix \ref{app:kolmo} further reports two spatial subsampling setups on Kolmogorov and the extrapolation setup of \citet{rozet2023}.
\begin{figure}
    \centering
    \includegraphics[width=\linewidth]{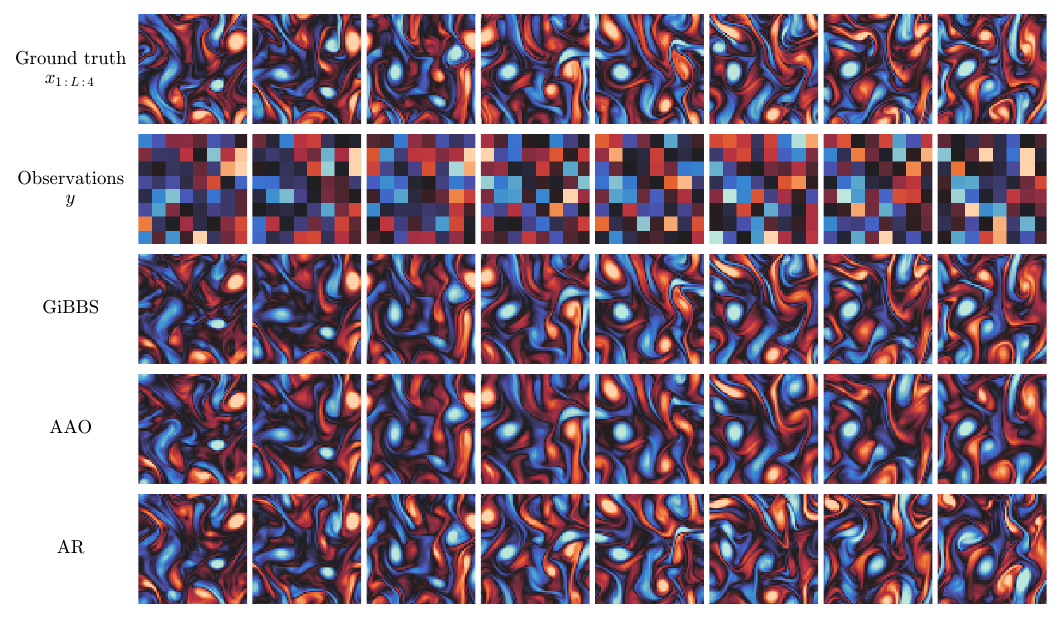}
    \caption{\textbf{One sample of a Kolmogorov trajectory for all methods}, in a 1 frame out of $4$,
    $8\times$ block mean observation setup, shown as vorticity at the observed frames $x_{1:L:4}$. Positive values (red) indicate counter-clockwise rotation and negative values (blue) clockwise rotation. GiBBS restores the fine details and high-frequency content of its AAO initialization, which gets the large-scale features right, but is overly-smoothed. AR fails to stay consistent, likely because observations that are coarse, intermittent and noisy constrain each window too weakly to correct the errors accumulated along its rollout. }
    \label{fig:kolmo_qualitative}
\end{figure}
\begin{table}[h]
\centering
\caption{Kolmogorov flow (mean $\pm$ std over 48 ground truths). One frame in 4 of $L = 32$ is observed through an $8 \times 8$ average pooling of the velocity, with noise $\sigma_y = 0.1$. GiBBS is initialized from the AAO draw. NFEs are the number of network evaluations per member, one window through the denoiser at one diffusion step, the initialization included. Time is the wall clock of a single member on one NVIDIA RTX A5000.}
\label{tab:kolmogorov_cost}
\small
\begin{tabular}{lccccc}
\toprule
\textsc{Method} & Skill ($\downarrow$) & SSR ($\to 1$) & CRPS ($\downarrow$) & NFEs & Time \\
\midrule
AR & $2.69${\scriptsize\,\color{black!65}$\pm$0.32} & $\mathbf{0.99}${\scriptsize\,\color{black!65}$\pm$0.06} & $1.33${\scriptsize\,\color{black!65}$\pm$0.17} & $1\,280$ & $85$\,s \\
AAO & $1.72${\scriptsize\,\color{black!65}$\pm$0.13} & $0.76${\scriptsize\,\color{black!65}$\pm$0.03} & $0.93${\scriptsize\,\color{black!65}$\pm$0.08} & $1\,280$ & $21$\,s \\
\cellcolor{gray!15}GiBBS (ours) & \cellcolor{gray!15}$\mathbf{1.60}${\scriptsize\,\color{black!65}$\pm$0.13} & \cellcolor{gray!15}$0.81${\scriptsize\,\color{black!65}$\pm$0.06} & \cellcolor{gray!15}$\mathbf{0.84}${\scriptsize\,\color{black!65}$\pm$0.07} & \cellcolor{gray!15}$22\,784$ & \cellcolor{gray!15}$7.4$\,min \\
\bottomrule
\end{tabular}
\end{table}
\newpage
\section{Discussion}
We introduce GiBBS, a scheme for assembling local diffusion models into arbitrarily long trajectories that, unlike autoregressive rollouts and all-at-once sampling, converges to the target posterior $p(x_{1:L} \mid y)$. Casting composition as Gibbs sampling over disjoint blocks recovers the strengths of both baselines: blocks are conditioned on complete Markov blankets, so observations anywhere along the horizon constrain the trajectory, and the Markovian structure lets every block of a given parity be updated independently. We do not claim that GiBBS is cheaper than other composition methods. The perspective we find most relevant is that of correctness, as a fast sampler that does not target the right distribution produces quick but wrong answers, which is of little use for data assimilation, where the posterior itself is the object of interest.

 On the Ornstein-Uhlenbeck process the chain converges to the exact posterior from an uninformed initialization, and on the chaotic Kuramoto-Sivashinsky and Kolmogorov systems GiBBS attains the best skill and CRPS of the three schemes.

While GiBBS asymptotically converges to the target posterior, we do not provide a rule regarding the number of cycles required to achieve convergence, nor a criterion to determine convergence. In practice, the number of cycles is a hyperparameter. Since GiBBS targets the true posterior, each additional cycle brings the chain closer to it, at the cost of more compute. The number of cycles is therefore a trade-off left to practitioners, depending on the budget they are willing to spend on good posterior samples. Being maximally parallel keeps this cost reasonable, and for long trajectories ($N > 2I$), GiBBS even requires fewer sequential denoiser calls than an AR pass.

Our main convergence experiments rely on analytical denoisers, and we do not claim to remove the approximation errors introduced by learned denoisers or conditional models. With learned denoisers, convergence holds only up to the approximations of the generative model and of the conditioning mechanism. On Ornstein-Uhlenbeck, however, replacing the analytical denoiser with a learned one leaves the convergence of GiBBS unchanged (Appendix~\ref{app:alpha_conv}). Since the three composition strategies share the same model, they inherit the same errors, and the comparison remains fair. GiBBS is the only one that targets the right distribution, and a better network can only bring it closer to it, whereas AR and AAO remain limited by their composition error, however accurate the model.

Finally, although Kolmogorov flow is already high-dimensional, with tens of thousands of degrees of freedom, it remains far from operational data assimilation systems such as global weather forecasting, where a forecast of a few days reaches $O(10^{10})$ dimensions \citep{andry2025appa}. We believe that GiBBS's ability to scale under operational conditions represents an important avenue for research.
\newpage
\subsection*{AI use statement}

In this work, we used generative AI tools to assist with code development and with language editing of the manuscript, including translation and rephrasing of author-written drafts. We have not used generative AI tools for research ideation: the method, its theoretical grounding and the experimental design are our own. We have reviewed all AI-assisted work. LLM-generated code was verified and tested for correctness by us, and every AI-edited reformulation was checked against our original drafts to ensure its technical content was preserved. We take responsibility for the final content of this work, including text, claims or artifacts produced with the aid of generative AI.

\bibliography{iclr2027_conference}
\bibliographystyle{iclr2027_conference}
\newpage
\appendix

\section{Evaluation metrics}
\label{app:metrics}

For each of $E$ ground-truth trajectories $x^e_{1:L}$, we draw an ensemble of $M$ trajectories $\hat{x}^{e,m}_{1:L}$ from the posterior $p(x_{1:L} \mid  y^e)$ and compute the metrics below for that ground truth. We then report their mean and standard deviation across the $E$ ground truths.

\paragraph{Skill} The root mean square error between the ensemble mean and the ground truth,
\begin{equation}
    \mathrm{Skill}_i = \sqrt{ \frac{1}{ED} \sum_{e=1}^{E} \sum_{d=1}^{D} \left( x^{e}_{i,d} - \frac{1}{M} \sum_{m=1}^{M} \hat{x}^{e,m}_{i,d} \right)^{\!2} } \, .
\end{equation}

\paragraph{Spread} The square root of the ensemble variance,
\begin{equation}
    \mathrm{Spread}_i = \sqrt{ \frac{1}{ED} \sum_{e=1}^{E} \sum_{d=1}^{D} \frac{1}{M-1} \sum_{m=1}^{M} \left( \hat{x}^{e,m}_{i,d} - \frac{1}{M} \sum_{n=1}^{M} \hat{x}^{e,n}_{i,d} \right)^{\!2} } \, .
\end{equation}

\paragraph{Spread-skill ratio} A calibrated ensemble has a spread matching its skill. Corrected for the finite ensemble size,
\begin{equation}
    \mathrm{SSR} = \sqrt{\frac{M+1}{M}} \, \frac{\mathrm{Spread}}{\mathrm{Skill}} \, ,
\end{equation}
A ratio below one indicates an overconfident posterior, above one an overdispersed one. This is a necessary but not sufficient condition for calibration.

\paragraph{CRPS} The continuous ranked probability score \citep{gneiting_calibrated_2005} assesses the full predictive distribution rather than its mean. We use the unbiased estimator
\begin{equation}
    \mathrm{CRPS}_i = \frac{1}{ED} \sum_{e=1}^{E} \left( \frac{1}{M} \sum_{m=1}^{M} \big\| \hat{x}^{e,m}_i - x^e_i \big\|_1 - \frac{1}{2M(M-1)} \sum_{m=1}^{M} \sum_{n=1}^{M} \big\| \hat{x}^{e,m}_i - \hat{x}^{e,n}_i \big\|_1 \right) \, .
\end{equation}
The first term penalizes the distance to the ground truth, the second rewards ensemble spread, so the score is minimized when the sampled distribution matches the true posterior.

\paragraph{Wasserstein distance} On OU only, where the posterior $p(x_{1:L} \mid y)$ is available in closed form, we additionally report the $W_1$ distance between the sampled and exact Gaussian posteriors.
\newpage
\section{Experiment details}
\label{app:setup}

\subsection{Systems}

\begin{table}[h]
\centering
\caption{Simulated systems and blanket geometry. $W$ is the window size, $C$ the size of the conditioning strip and $B = W - 2C$ the block size. Trajectory lengths satisfy $L = W + (N-1)B$.}
\begin{tabular}{lccccccc}
\toprule
 & State dimension & $L$ & $\Delta\tau$ & $W$ & $B$ & $C$ & $N$ \\
\midrule
OU & $1$ & $100$ & --- & $16$ & $14$ & $1$ & $7$ \\
Lorenz-63 & $3$ & $128$ & $0.025$ & $9$ & $7$ & $1$ & $18$ \\
KS & $64$ & $254$ & $0.8$ & $9$ & $7$ & $1$ & $36$ \\
Kolmogorov & $2 \times 64^2$ & $32$ & $0.2$ & $5$ & $3$ & $1$ & $10$ \\
\bottomrule
\end{tabular}
\end{table}

OU is simulated through its exact discretization, Lorenz-63 with RK4, KS with ETDRK4 using $8$ substeps per outer step on a periodic domain of length $64$ over $64$ grid points, and Kolmogorov pseudo-spectrally in vorticity form at $Re = 1000$ on $[0, 2\pi]^2$.

\subsection{Stochasticity}

We made Lorenz-63 and KS stochastic through noise added in the transition process, of standard deviation $\sigma\sqrt{\Delta\tau}$ so that its variance scales with the time step, as in an Euler-Maruyama discretization: $\sigma = 1$ for Lorenz ($0.158$ per step at $\Delta\tau = 0.025$), and $\sigma = 0.078$ for KS, spatially white ($0.07$ per step, so $\sim 5\%$ of the field's std at $\Delta\tau = 0.8$). Both sit above the observation noise, so the dominant uncertainty is the process rather than the sensor. Kolmogorov is stochastic by construction instead: it is solved at $256^2$ and stored at $64^2$, so the unresolved scales act as model error on the coarse dynamics.

\subsection{Models}

All models use EDM preconditioning \citep{karras2022elucidating} with a rectified noise schedule \cite{liu2022flow}, trained for $10^5$ updates with AdamW on $1024$ trajectories, with $256$ held out for validation and $128$ for testing. For Lorenz-63, the state has no spatial extent, so the convolutions run along time: a residual 1-D CNN over the three components. For KS and Kolmogorov the $W$ frames of a window are stacked along the channel dimension and the convolutions act on space alone, with circular padding since both domains are periodic: a 1-D U-Net over the $64$ grid points for KS, and a 2-D U-Net over the $64 \times 64$ velocity field for Kolmogorov. The same model is used for AR, AAO and GiBBS thanks to the masking strategy defined in Section \ref{sec:experiments}.

\begin{table}[h]
\centering
\caption{Architectures and training configurations.}
\begin{tabular}{lccccc}
\toprule
 & Hidden channels & Params & Batch & Learning rate & Schedule \\
\midrule
Lorenz-63 & $[64]$ & $132$k & $64$ & $10^{-3}$ & linear \\
KS & $[32, 64, 128, 128]$ & $1.5$M & $64$ & $3 \times 10^{-4}$ & cosine \\
Kolmogorov & $[96, 192, 384]$ & $24.9$M & $128$ & $5 \times 10^{-4}$ & cosine \\
\bottomrule
\end{tabular}
\end{table}

OU requires no network: its prior is Gaussian, so the exact denoiser is available in closed form \citep{sarkka2013}.

\subsection{Sampling}

Trajectories are drawn with a predictor-corrector sampler \citep{song2021scorebased, rozet2023}: each step runs a number of Langevin corrections of amplitude $\delta = 0.1$, followed by one predictor step.

\begin{table}[h]
\centering
\caption{Sampling configurations. GiBBS is initialized from an AR pass on Lorenz-63 and KS, from an AAO sample for Kolmogorov and from an uninformed start (random trajectory from the dataset) for OU.}
\begin{tabular}{lccccc}
\toprule
 & Steps & Corrections & MMPS iterations & Members & GiBBS cycles \\
\midrule
OU & $128$ & $2$ & $32$ & $128$ & $64$ \\
Lorenz-63 & $128$ & $2$ & $2$ & $256$ & $16$ \\
KS & $128$ & $2$ & $4$ & $16$ & $16$ \\
Kolmogorov & $64$ & $1$ & $2$ & $16$ & $16$ \\
\bottomrule
\end{tabular}
\end{table}

\subsection{Observation setups}

Observations are generated as $y = \mathcal{A}(x) + \epsilon$ with $\epsilon \sim \mathcal{N}(0, \sigma_y^2 I)$, where $\mathcal{A}$ selects frames, components or spatial block means (Table~\ref{tab:setups}). On Ornstein-Uhlenbeck, the interpolation task is noiseless ($\sigma_y^2 = 10^{-5}$, kept non-zero for numerical stability for the conditioning of AAO, other setups are analytical), while the data assimilation task observes one frame in $15$ with a substantial noise variance $\sigma_y^2 = 0.5$.
On the learned systems, $\sigma_y = 0.01$ in normalized units for Lorenz-63 and KS, below their process noise, so the dominant uncertainty is the dynamics rather than the sensor; Kolmogorov uses $\sigma_y = 0.1$, the value used by \citet{rozet2023} for the same observation process. On Lorenz-63, only the first component, $a$, is observed. The additional setups of Appendix~\ref{app:qualitative} are described in their captions.
\begin{table}[h]
\centering
\caption{Observation setups reported in the main text.}
\label{tab:setups}
\footnotesize
\begin{tabular}{llccc}
\toprule
System & Setup & Noise & Observed fraction & Ground truths \\
\midrule
OU (1st) & frames $0$--$15$ and $84$--$99$ & $\sigma_y^2 = 10^{-5}$ & $32\%$ & $64$ \\
OU (2nd) & 1 frame in $15$ & $\sigma_y^2 = 0.5$ & $7.1\%$ & $64$ \\
Lorenz-63 & $a$ only, frames $0$--$8$ and $119$--$127$ & $\sigma_y = 0.01$ & $4.7\%$ & $64$ \\
KS & 1 frame in $16$, full resolution & $\sigma_y = 0.01$ & $6.3\%$ & $48$ \\
Kolmogorov & 1 frame in $4$, $8\times$ block mean & $\sigma_y = 0.1$ & $0.391\%$ & $48$ \\
\bottomrule
\end{tabular}
\end{table}
\newpage
\section{GiBBS: supplementary materials}
\subsection{Convergence} \label{app:alpha_conv}
\begin{figure}[h]
    \centering
    \includegraphics[width=\linewidth]{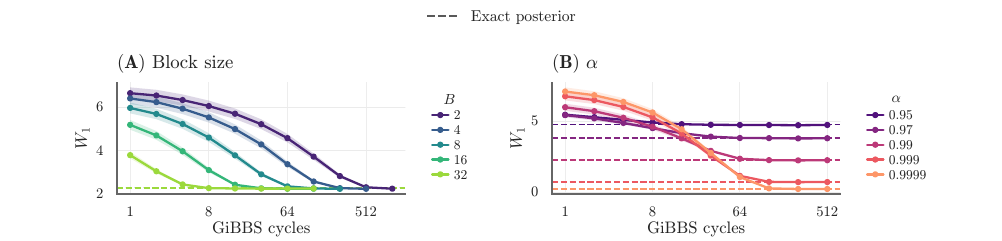}
    \caption{\textbf{Convergence on Ornstein-Uhlenbeck: ablation on $B$ and $\alpha$.} \textbf{(A)}. The number of cycles required to reach convergence decreases as the block size increases. \textbf{(B)}. The autocorrelation length of OU is $l_{\text{autocorr}} = -1/\ln \alpha$. The shorter $\alpha$ it is, the fewer GiBBS cycles are needed to reach the true posterior. For a given $L$, observations constrain a smaller neighborhood, leaving a posterior closer to the prior away from them, so less information has to travel along the horizon. The observation setup is the interpolation one with only $1$ frame observed at each end, with $L = 100$, $B = 14$, $C = 1$, GiBBS initialized blindly from a trajectory of the process, metrics reported with $64$ ground truths with $128$ members each. }
    \label{fig:alpha_ablation}
\end{figure}

\begin{figure}[h]
    \centering
    \includegraphics[width=\linewidth]{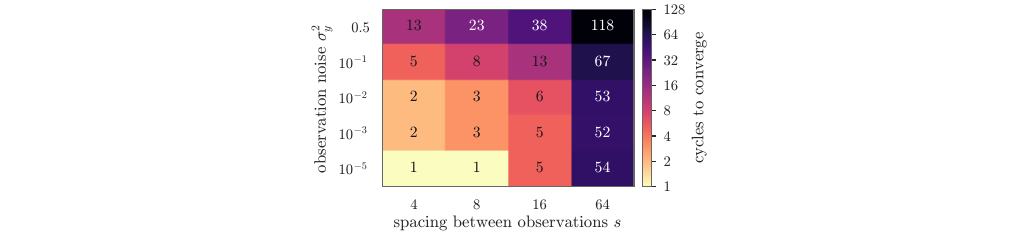}
    \caption{\textbf{Convergence on Ornstein-Uhlenbeck: ablation on $s$ and $\sigma_y^2$.}
    Trajectories of length $L = 66$ ($\alpha = 0.99$) are observed every $s$ frames with noise of variance $\sigma_y^2$ on each observation.
    GiBBS uses blocks of size $B = 8$ and order $k = 1$ and is initialized blindly from a trajectory of the process.
    Each cell gives the number of cycles after which GiBBS has closed $95\%$ of the gap between its initial $W_1$ and that of the exact posterior (64 ground truths, 128 members each). Convergence slows down as observations get sparser, since information must travel across the $s/B$ blocks separating two observations (as in the block ablation), and as they get noisier since a noisy observation constrains its frame less and leaves the segments between observations coupled.
}
    \label{fig:heatmap_conv}
\end{figure}

\begin{figure}
    \centering
    \includegraphics[width=\linewidth]{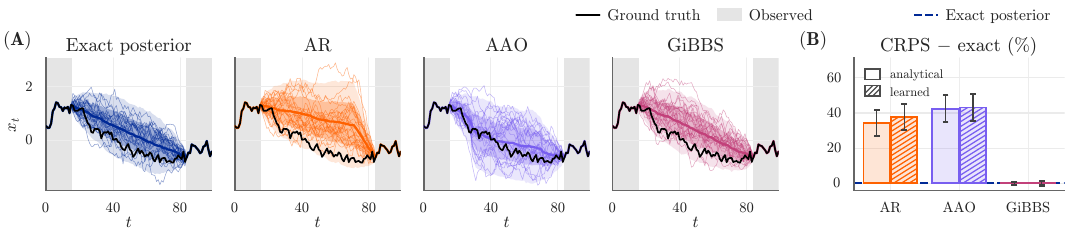}
    \caption{\textbf{Ornstein-Uhlenbeck interpolation task with learned masked denoiser.} (\textbf{A}). Posterior samples, 24 per method with their mean and quantile envelope, using a shared learned masked denoiser for all methods. (\textbf{B}). CRPS excess ($\downarrow$) over the exact posterior for all methods, using analytical and learned denoiser. AR and AAO produce slightly higher CRPS due to approximations arising when learning the denoiser, while GiBBS converges to the exact posterior nonetheless.}
    \label{fig:ou_learned}
\end{figure}
\newpage
Figure~\ref{fig:ou_learned} shows that the convergence of GiBBS is unchanged when the denoiser is no longer analytical but learned by a neural network. Here, the denoiser is trained with masking as described in Section~\ref{section:experimental_setup} (architectural conditioning). To isolate the approximations of the denoiser from those of observation assimilation, the observations are incorporated architecturally rather than through posterior sampling (MMPS). The trained model is thus a small masked residual MLP ($W = 16$) with Karras preconditioning and a rectified noise schedule. It is trained to receive observations at random frames anywhere in the window, and takes the mask as input. It is trained for $300$k steps on windows drawn on the fly from the exact stationary law of the process.
\subsection{Runtime} \label{app:mmps}
\begin{table}[H]
\centering
\caption{Wall clock of one ensemble of 16 members on one NVIDIA RTX A5000, every sampler timed with and without MMPS in the same job on the same card. NFEs are the number of network evaluations per member, the same in both cases. On Kolmogorov, the members are drawn 8 at a time to fit in GPU memory. MMPS adds a sequential bottleneck because each of its iterations requires a vector-Jacobian product through the denoiser. GiBBS suffers more from it than AR, as each color usually contains observed windows whereas AR applies MMPS only to the current window if it receives observations.}
\label{tab:mmps_time}
\small
\begin{tabular}{clccc}
\toprule
\textsc{System} & \textsc{Method} & NFEs & With MMPS & Without MMPS \\
\midrule
 & AR & $13\,824$ & $11$\,min & $2.3$\,min \\
 & AAO & $13\,824$ & $38$\,s & $3.7$\,s \\
 & \cellcolor{gray!15}GiBBS (AR init.) & \cellcolor{gray!15}$238\,080$ & \cellcolor{gray!15}$31$\,min & \cellcolor{gray!15}$4.4$\,min \\
 & \cellcolor{gray!15}GiBBS (AAO init.) & \cellcolor{gray!15}$238\,080$ & \cellcolor{gray!15}$20$\,min & \cellcolor{gray!15}$2.1$\,min \\
\multirow{-5}{*}{KS} & \cellcolor{gray!15}GiBBS (blind init.) & \cellcolor{gray!15}$224\,256$ & \cellcolor{gray!15}$19$\,min & \cellcolor{gray!15}$2.1$\,min \\
\midrule
 & AR & $1\,280$ & $4.2$\,min & $40$\,s \\
 & AAO & $1\,280$ & $5.2$\,min & $35$\,s \\
\multirow{-3}{*}{Kolmogorov} & \cellcolor{gray!15}GiBBS (AAO init.) & \cellcolor{gray!15}$22\,784$ & \cellcolor{gray!15}$94$\,min & \cellcolor{gray!15}$11$\,min \\
\bottomrule
\end{tabular}
\end{table}
\newpage
\section{Assimilation results}
\label{app:qualitative}
\subsection{Lorenz-63}
An additional experiment was carried out on the Lorenz-63 system
\citep{lorenz1963}, the 3-dimensional ODE $\dot{a} = \sigma(b-a)$,
$\dot{b} = a(\rho-c)-b$, $\dot{c} = ab-\beta c$, with $\sigma=10$, $\rho=28$, $\beta=\tfrac{8}{3}$, integrated with a fourth-order Runge-Kutta scheme at $\Delta\tau = 0.025$, in order to highlight the poor propagation of information in AAO. Since Lorenz-63 is a first-order Markov system, $C = 1$ is the natural choice. With this setting, however, the AR sampler diverged for some of its ensemble members, as its context was then limited to $W-2$ states (Table~\ref{tab:lorenz}). Setting $C = 2$ resolved this issue since with a longer context AR generates more consistent trajectories and no longer becomes unstable when it is pulled towards the last observed window (Table~\ref{tab:lorenz_k2}).
\begin{table}[h]
\centering
\caption{Lorenz-63 (mean $\pm$ std over 64 ground truths). Only $a$ is observed, on the
first and last 9 frames of $L = 128$, with noise $\sigma_y = 0.01$. The observations enter through MMPS guidance. GiBBS ($C=1$) runs 16 cycles, started from the AR pass. The bootstrap particle filter (BPF) is the reference, against which $W_1$ is measured on the unobserved frames; for the BPF itself, $W_1$ is measured between two independent runs of the filter, the floor of the metric. Time is the wall clock of a single member on one NVIDIA RTX A5000. $^{*}$The autoregressive pass diverges on $4.7\%$ of its
members the starred entries are dominated by those members.}
\label{tab:lorenz}
\small
\begin{tabular}{lccccc}
\toprule
\textsc{Method} & Skill ($\downarrow$) & SSR ($\to 1$) & CRPS ($\downarrow$) & $W_1$ ($\downarrow$) & Time \\
\midrule
BPF (reference) & $0.31${\scriptsize\,\color{black!65}$\pm$0.21} & $1.15${\scriptsize\,\color{black!65}$\pm$0.56} & $0.12${\scriptsize\,\color{black!65}$\pm$0.08} & $2.50${\scriptsize\,\color{black!65}$\pm$1.09} & -- \\
\midrule
AR & $1.11^{*}${\scriptsize\,\color{black!65}$\pm$1.63} & $15.19^{*}${\scriptsize\,\color{black!65}$\pm$5.18} & $0.28${\scriptsize\,\color{black!65}$\pm$0.09} & $29.63${\scriptsize\,\color{black!65}$\pm$33.21} & $39$\,s \\
AAO & $0.88${\scriptsize\,\color{black!65}$\pm$0.04} & $0.84${\scriptsize\,\color{black!65}$\pm$0.04} & $0.46${\scriptsize\,\color{black!65}$\pm$0.03} & $20.59${\scriptsize\,\color{black!65}$\pm$1.03} & $5.5$\,s \\
\cellcolor{gray!15}GiBBS (ours) & \cellcolor{gray!15}$\mathbf{0.62}${\scriptsize\,\color{black!65}$\pm$0.17} & \cellcolor{gray!15}$\mathbf{1.10}${\scriptsize\,\color{black!65}$\pm$0.41} & \cellcolor{gray!15}$\mathbf{0.26}${\scriptsize\,\color{black!65}$\pm$0.09} & \cellcolor{gray!15}$\mathbf{13.68}${\scriptsize\,\color{black!65}$\pm$3.97} & \cellcolor{gray!15}$3.6$\,min \\
\bottomrule
\end{tabular}
\end{table}

\begin{figure}
    \centering
    \includegraphics[width=\linewidth]{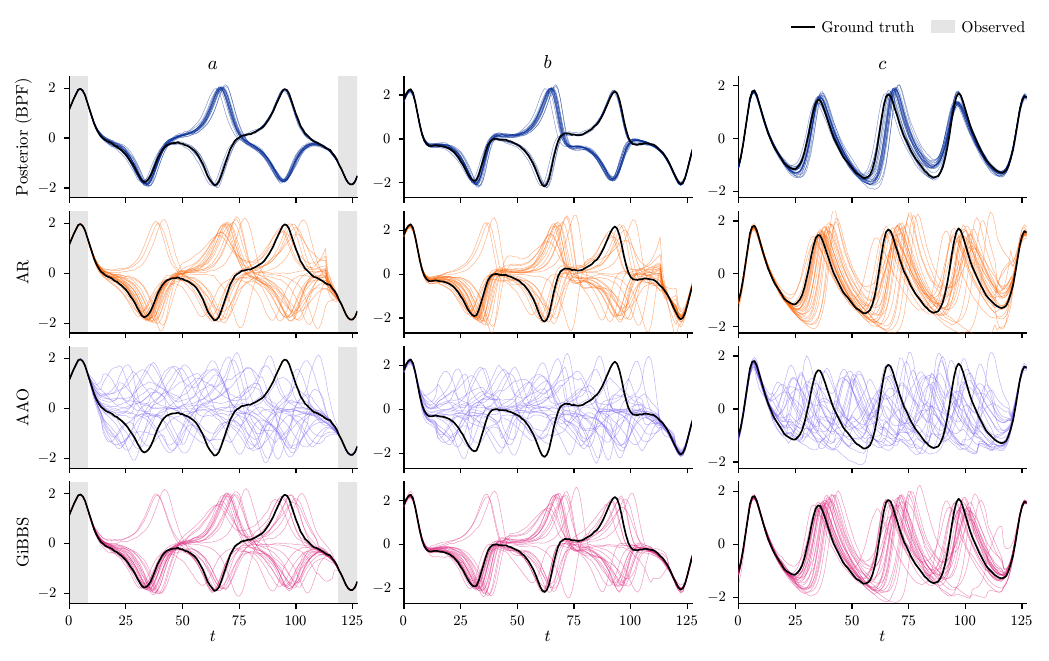}
    \caption{\textbf{Trajectories from Lorenz-63 in a sparse interpolation setup, for all methods.} Each panel shows $24$ of $256$ members over the ground truth (black). The top row is the reference: a bootstrap particle filter (BPF) with $2^{18}$ particles to draw trajectories from the exact posterior $p(x_{1:L} \mid y)$. AAO gives trajectories that no longer even resemble the prior and are outright discontinuous, a symptom of the limited overlap between windows. AR performs reasonably well until the end of its trajectories, which have drifted far from the last observation and are therefore stitched back onto it discontinuously. GiBBS resolves this and smoothly accommodates the last observed window.}
\end{figure}
\begin{table}
\centering
\caption{Lorenz-63 with $C = 2$ (mean $\pm$ std over 64 ground truths). Same setup as Table~\ref{tab:lorenz}, with blocks of $B = 5$ frames and a shift of $2$. With a wider conditioning strip, AR no longer diverges: each window is generated from $2C = 4$ past frames instead of $2$, so the rollout tracks the dynamics more closely and reaches the far observations with a smaller mismatch. At $C = 1$, observing a single component at both ends of a long gap makes the problem very sparse and ill-conditioned for AR. The rollout drifts across the gap, so that once it reaches the right-boundary window, the observations there sit far from its current state, and MMPS must pull it back abruptly, which destabilizes posterior sampling in that window.}
\label{tab:lorenz_k2}
\vspace{5pt}
\footnotesize
\begin{tabular}{l|ccc}
\toprule
& \multicolumn{3}{c}{Lorenz-63, $C=2$} \\
& Skill ($\downarrow$) & SSR ($\to 1$) & CRPS ($\downarrow$) \\
\midrule
AR & $0.53_{\pm 0.20}$ & $1.10_{\pm 0.23}$ & $0.23_{\pm 0.09}$ \\
AAO & $0.86_{\pm 0.07}$ & $\mathbf{0.91_{\pm 0.06}}$ & $0.45_{\pm 0.04}$ \\
GiBBS & $\mathbf{0.49_{\pm 0.21}}$ & $1.12_{\pm 0.27}$ & $\mathbf{0.21_{\pm 0.09}}$ \\
\bottomrule
\end{tabular}
\end{table}

\FloatBarrier
\subsection{Kuramoto-Sivashinsky} \label{App:KS}
\begin{figure}[H]
    \centering
    \includegraphics[width=\linewidth]{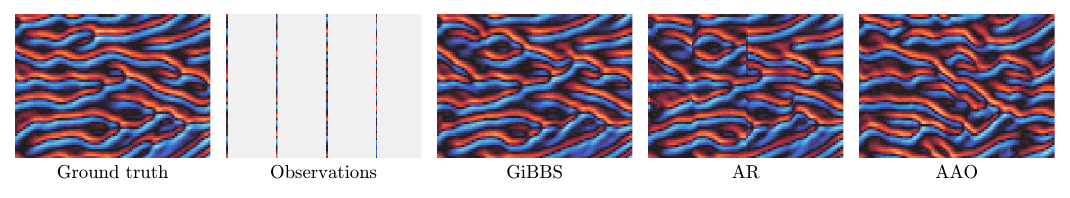}
    \caption{One sample of a segment of a KS trajectory for all methods, in a 1 frame out of 32, full spatial resolution setup, $\sigma_y = 0.01$}
    \label{fig:KS_time32}
\end{figure}
\begin{figure}[H]
    \centering
    \includegraphics[width=\linewidth]{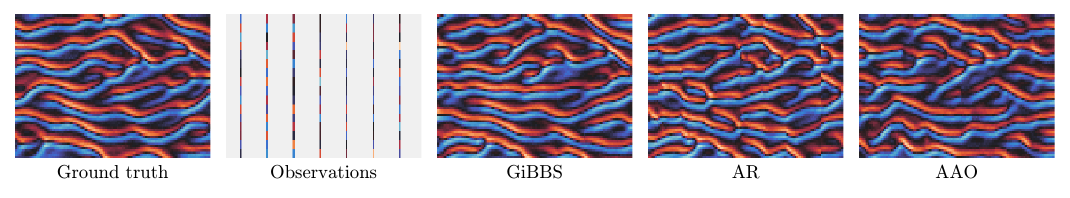}
    \caption{One sample of a segment of a KS trajectory for all methods, in a 1 frame out of 16, 4$\times$ block mean observation setup, $\sigma_y = 0.01$}
    \label{fig:KS_time16_space4}
\end{figure}
\begin{figure}[H]
    \centering
    \begin{subfigure}{\linewidth}
        \centering
        \includegraphics[width=0.85\linewidth]{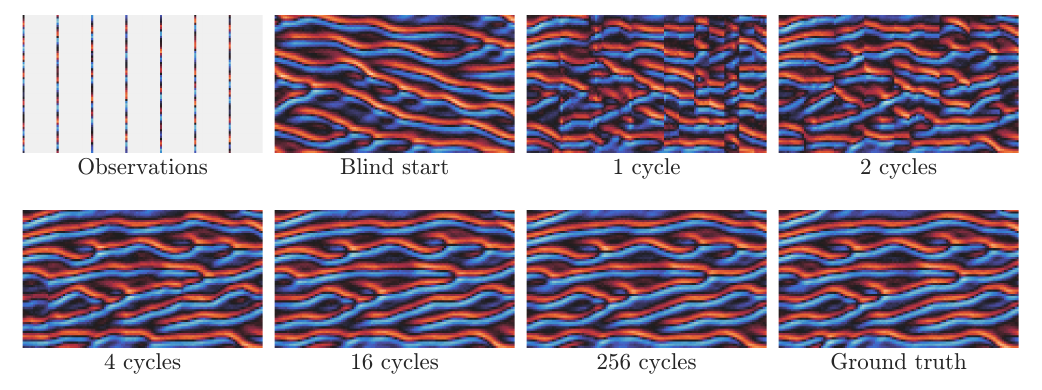}
        \caption{Visual effect of cycling from a blind start. The first cycle pulls each block towards the observations while it must also agree with its neighbors coming from the blind start. This leaves discontinuities at the block boundaries, but they are rapidly smoothed out and after a few cycles the trajectory resembles the ground truth.}
        \label{fig:ks_cycles_a}
    \end{subfigure}

    \vspace{0.6em}

    \begin{subfigure}{\linewidth}
        \centering
        \includegraphics[width=\linewidth]{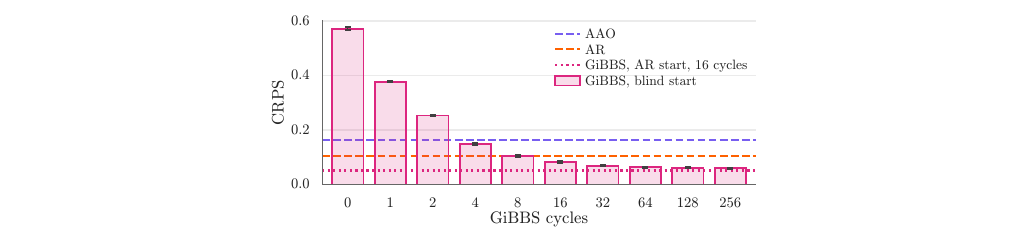}
        \caption{CRPS against the number of cycles from a blind start. Starting far worse, the chain overtakes AAO after 4 cycles and matches AR after 8, then reaches GiBBS AR initialized with enough cycles.}
        \label{fig:ks_cycles_b}
    \end{subfigure}
    \caption{\textbf{Analysis of the effect of cycling from a blind start on KS.}}
    \label{fig:ks_cycles}
\end{figure}
\begin{figure}
    \centering
    \includegraphics[width=\linewidth]{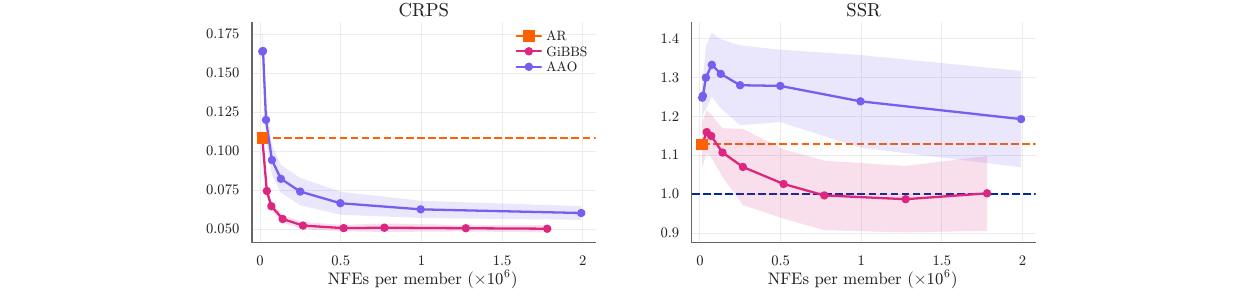}
    \caption{\textbf{CRPS ($\downarrow$) and SSR ($\rightarrow 1$) for an increasing computational budget on the KS $1$ in $16$ frames observation setup.}
    The budget is the number of network evaluations (NFEs) per member. AAO spends a larger budget on more Langevin corrections per diffusion step and GiBBS on more cycles. GiBBS starts from the AR pass so its curve starts at the AR point. The cost of AR is set by its sequential pass over the windows of the trajectory. Its value is therefore shown as a dashed line across the whole budget range.
    As the budget grows, AAO plateaus at a higher CRPS than GiBBS and remains overdispersed (SSR $> 1$), while GiBBS reaches an SSR of $1$. This is expected, as GiBBS converges to the true posterior given enough cycles, while the score approximation of AAO remains biased whatever the number of corrections.}
    \label{fig:ks_budget}
\end{figure}

\subsection{Kolmogorov}\label{app:kolmo}
\begin{figure}[H]
    \centering
    \includegraphics[width=\linewidth]{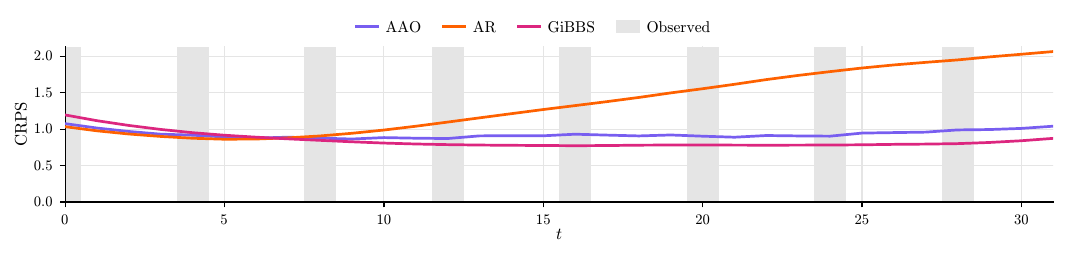}
    \caption{\textbf{CRPS over the trajectory for the three methods on Kolmogorov}, averaged over $48$ ground truths. Observations are $8\times$ block mean coarsened and are collected every 4 frames. The window size being $W = 5$, every one of them receives a noisy observation ($\sigma_y = 0.1$), which explains the absent drift-then-pull back phenomenon for AR, which accumulate errors along its rollout. AAO does not suffer from this divergence and GiBBS improves its CRPS.}
    \label{fig:kolmo_error}
\end{figure}

\begin{table}[h]
\centering
\caption{\textbf{Ablation on the context size $C$ and the shift $s_i$ for GiBBS on Kolmogorov flow.} One denoiser of $W = 7$ frames serves all experiments, with varying context, block size $B = W - 2C$ and shift $s_i$. Using a bigger context size ($C = 2$ rather than $C = 1$) does not improve the skill and CRPS of GiBBS, but slightly improves its calibration. The observation setup is the same as in the main text: one frame in 4 of the trajectory is observed through an $8 \times 8$ average pooling of the velocity, with noise $\sigma_y = 0.1$ and GiBBS is
started from the AAO draw. The metrics are computed over 48 ground truths.}
\label{tab:kolmogorov_context}
\small
\begin{tabular}{cccccc}
\toprule
$C$ & $B$ & $s_i$ & Skill ($\downarrow$) & SSR ($\to 1$) & CRPS ($\downarrow$) \\
\midrule
1 & 5 & 2 & $\mathbf{1.47}${\scriptsize\,\color{black!65}$\pm$0.12} & $0.72${\scriptsize\,\color{black!65}$\pm$0.03} & $\mathbf{0.79}${\scriptsize\,\color{black!65}$\pm$0.06} \\
1 & 5 & 1 & $1.49${\scriptsize\,\color{black!65}$\pm$0.12} & $0.73${\scriptsize\,\color{black!65}$\pm$0.03} & $0.80${\scriptsize\,\color{black!65}$\pm$0.06} \\
2 & 3 & 1 & $1.51${\scriptsize\,\color{black!65}$\pm$0.11} & $\mathbf{0.78}${\scriptsize\,\color{black!65}$\pm$0.03} & $0.80${\scriptsize\,\color{black!65}$\pm$0.06} \\
\bottomrule
\end{tabular}
\end{table}

\begin{figure}[h]
    \centering
    \begin{subfigure}{\linewidth}
        \centering
        \includegraphics[width=\linewidth]{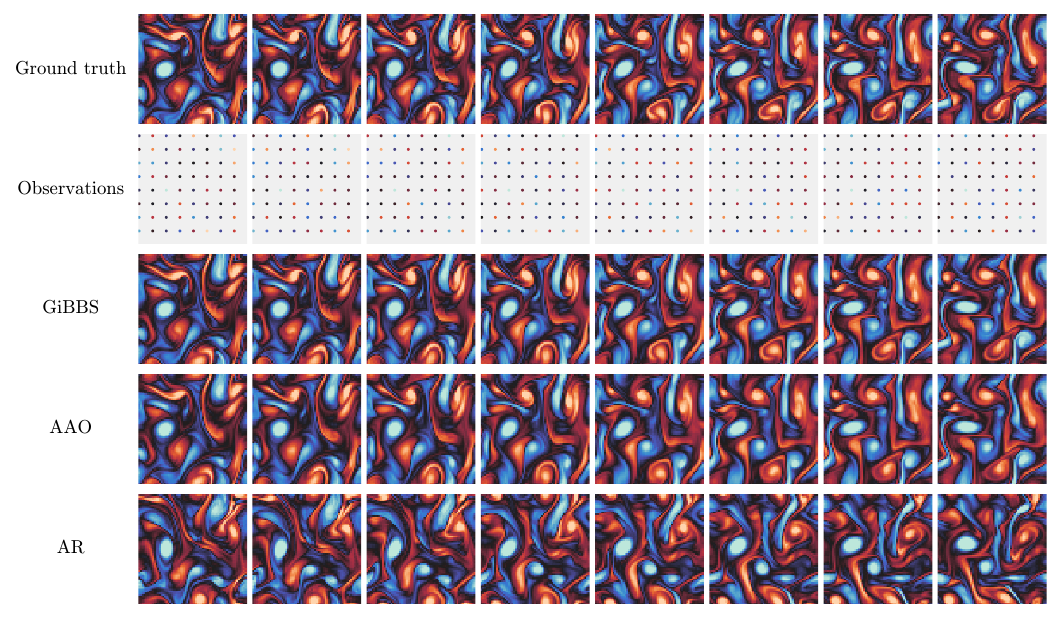}
        \caption{Subsampling every $8$ grid points.}
        \label{fig:kolmo_8}
    \end{subfigure}
    \vspace{0.5em}
    \begin{subfigure}{\linewidth}
        \centering
        \includegraphics[width=\linewidth]{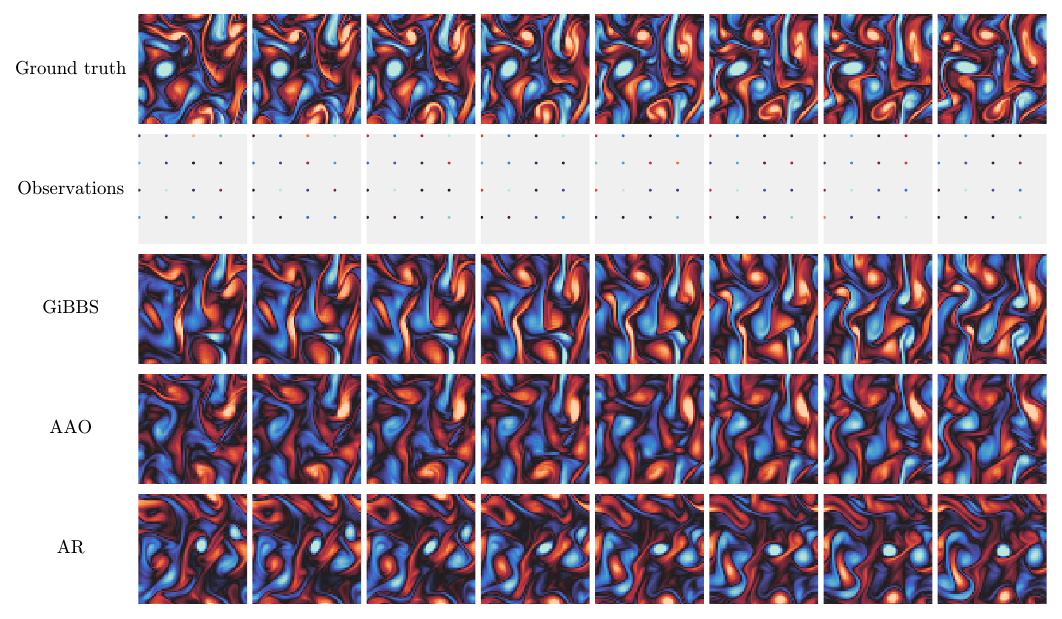}
        \caption{Subsampling every $16$ grid points.}
        \label{fig:kolmo_16}
    \end{subfigure}
    \caption{\textbf{Spatial subsampling of the grid for Kolmogorov flow, $L = 32$, last $8$ frames.} Every frame is observed on a regular subgrid, keeping one point every $8$ (a) or $16$ (b) grid points in each direction. GiBBS and AAO both recover the large-scale vortex structure, while AR drifts away from the ground truth along its rollout. GiBBS resolves some parts of the fine structures that were absent with AAO.}
    \label{fig:kolmo_subsampling}
\end{figure}
\begin{figure}[h]
    \centering
    \includegraphics[width=\linewidth]{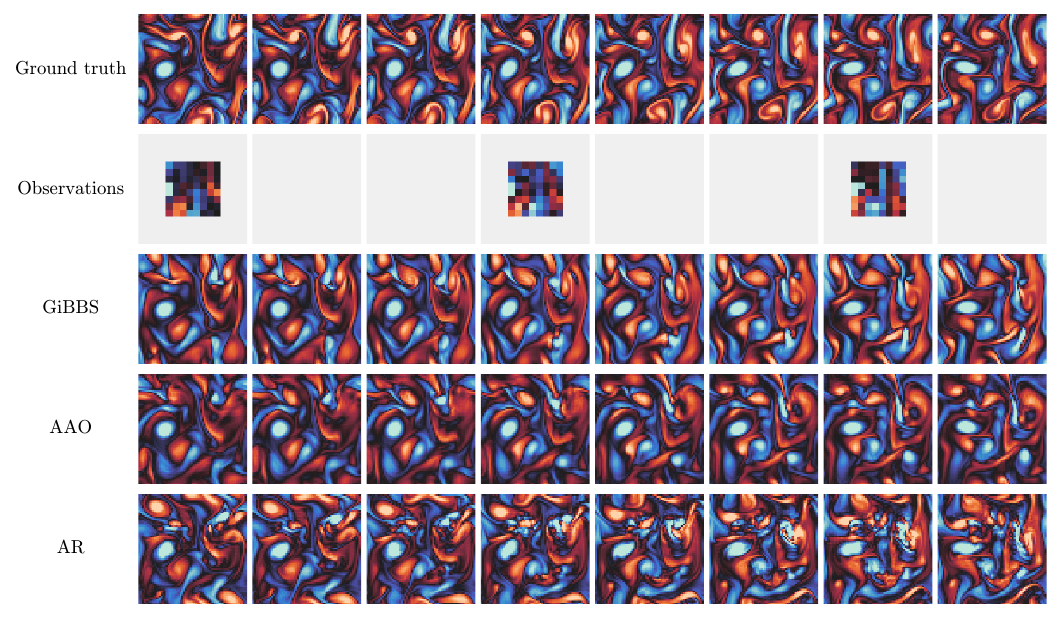}
    \caption{\textbf{Extrapolation setup for Kolmogorov flow, $L = 32$, last $8$ frames.} The sensor reports a $4\times$ block mean of the velocity over the central $8\times 8$ coarse cells only, on one frame in three, with noise $\sigma_y = 0.01$, as in the extrapolation setup of \citet{rozet2023}.}
    \label{fig:kolmo_extra}
\end{figure}

\begin{figure}[h]
    \centering
    \includegraphics[width=\linewidth]{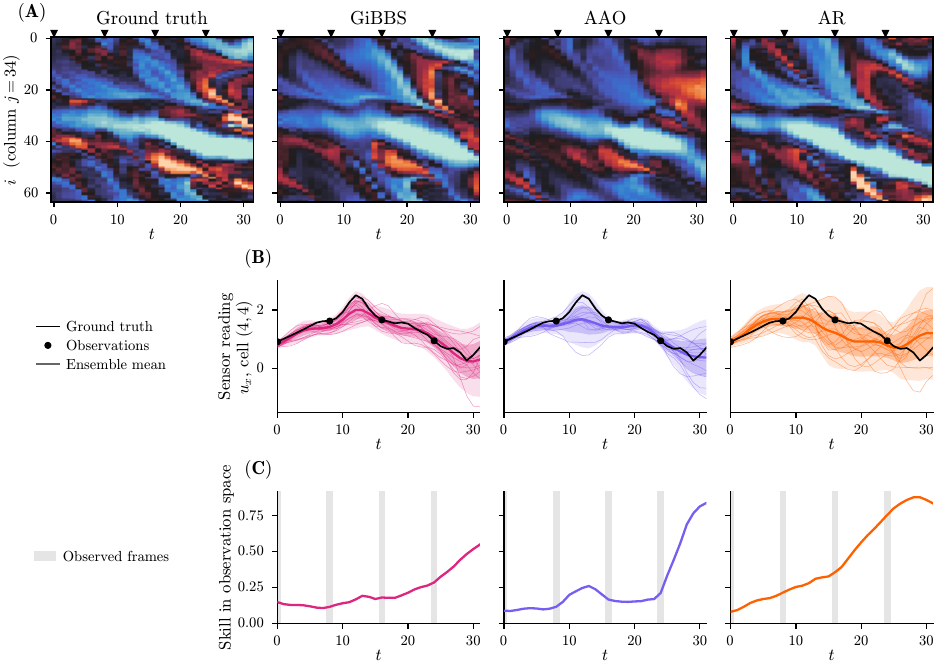}
    \caption{\textbf{Time evolution of one Kolmogorov assimilation.}
    One frame in 8 of a trajectory of $L = 32$ frames is observed ($t = 0, 8, 16, 24$), through an
    $8 \times 8$ average pooling of the velocity with noise $\sigma_y = 0.1$; 16 members per method,
    GiBBS started from the AAO draw.
    \textbf{(A)} Hovm\"oller diagram of the vorticity along one pixel column $j = 34$, time on the
    horizontal axis. Triangles mark the observed frames.
    \textbf{(B)} The $u_x$ reading of the sensor of one cell $(4, 4)$, $\mathcal{A}(x)_t$: the members
    (thin lines), their mean and $\pm 1\sigma$, $\pm 2\sigma$ bands, against the ground truth and its
    observed values (dots).
    \textbf{(C)} Skill in observation space, $\| \mathcal{A}(\bar{x}_t) - \mathcal{A}(x^\star_t) \|$
    (RMS over all 128 sensor readings of frame $t$), with $\bar{x}$ the ensemble mean; grey bands mark
    the observed frames.
    GiBBS stays closest to the observations over the whole trajectory, and its error grows slowly
    between observations. AR drifts steadily and is not pulled back at the observed frames.}
    \label{fig:hovmoller_big}
\end{figure}
\begin{figure}
    \centering
    \includegraphics[width=\linewidth]{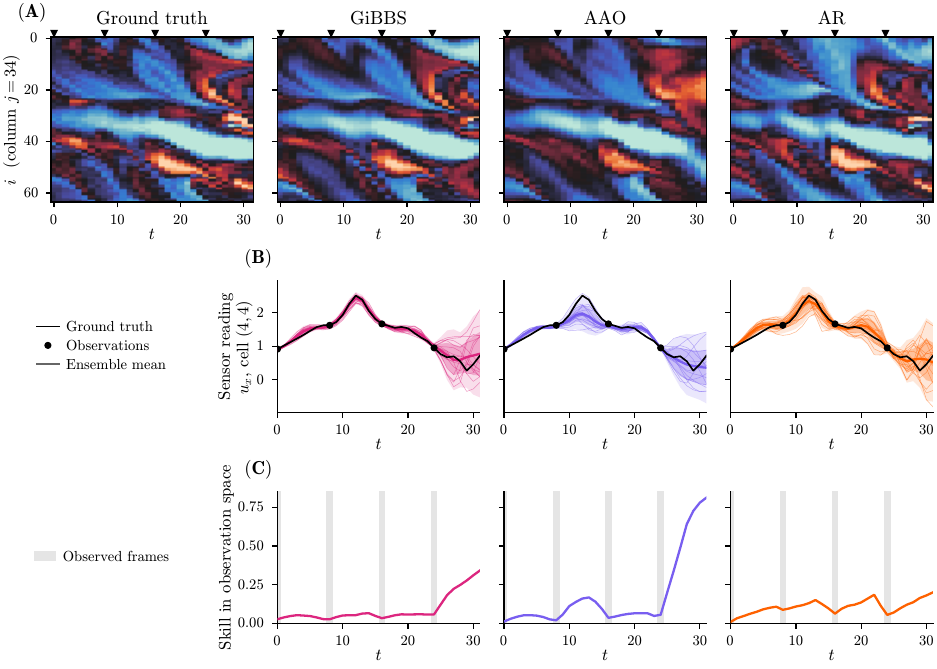}
    \caption{\textbf{Time evolution of one Kolmogorov assimilation with a smaller observation noise $\sigma_y^2 = 0.01$.} GiBBS still stays the closest to the observations while keeping temporal consistency between the second and third observation, what AAO misses. In this setting with less noise, AR is able to reconnect with the observations but still diverges during the time between them.}
    \label{fig:hovmoller_small}
\end{figure}

\section{Compute resources}
\label{app:resources}
All models were trained on a single NVIDIA RTX A5000 GPU on an internal academic cluster. Training takes under an hour for Lorenz-63, a few hours for KS, and about a day for Kolmogorov, whose network is two orders of magnitude larger. The code will be released on GitHub after the reviewing process.
\newpage

\end{document}